\documentclass[11pt]{article}

\PassOptionsToPackage{table}{xcolor}

\usepackage[preprint]{acl}

\usepackage{times}
\usepackage{latexsym}
\usepackage[T1]{fontenc}
\usepackage[utf8]{inputenc}
\usepackage{microtype}
\usepackage{inconsolata}
\usepackage{xspace}
\usepackage{amssymb}
\usepackage{bm}
\usepackage{graphicx}
\usepackage{multirow}
\usepackage{booktabs}
\usepackage{array}
\usepackage{pifont}
\usepackage{enumitem}
\usepackage{fontawesome5}
\usepackage[most]{tcolorbox}

\usepackage{amsmath,amsfonts,bm}

\def\eqref#1{equation~\ref{#1}}

\def\1{\bm{1}}

\DeclareMathAlphabet{\mathsfit}{\encodingdefault}{\sfdefault}{m}{sl}
\SetMathAlphabet{\mathsfit}{bold}{\encodingdefault}{\sfdefault}{bx}{n}

\setlist[itemize]{leftmargin=*, topsep=3pt, itemsep=2pt, parsep=0pt}

\definecolor{oursblue}{RGB}{221,230,242}
\definecolor{ovBlue}{HTML}{4D72A5}
\definecolor{grpBg}{HTML}{F3F4F6}
\definecolor{gainGreen}{HTML}{256B45}
\definecolor{dropRed}{HTML}{9E3B2B}
\definecolor{tkCream}{HTML}{FCFBF7}
\definecolor{tkPill}{HTML}{F3EFE3}
\definecolor{tkBorder}{HTML}{3A3A3A}
\definecolor{tkInk}{HTML}{222222}
\definecolor{tkAccent}{HTML}{C47D3B}
\definecolor{appBg}{HTML}{F9FAFC}
\definecolor{appBar}{HTML}{345785}
\definecolor{appRule}{HTML}{CFD8E3}

\newcommand{\benchmark}{\textsc{InfraMaint}\xspace}
\newcommand{\TaskNum}{157\xspace}
\newcommand{\RepoNum}{9\xspace}
\newcommand{\CandNum}{1{,}693\xspace}
\newcommand{\cmark}{\textcolor{green!55!black}{\ding{51}}}
\newcommand{\xmark}{\textcolor{red!70!black}{\ding{55}}}
\newcommand{\oragain}[1]{\makebox[3.0em][l]{\,\fontsize{6.2pt}{6.2pt}\selectfont\textcolor{gainGreen}{({#1})}}}
\newcommand{\oradrop}[1]{\makebox[3.0em][l]{\,\fontsize{6.2pt}{6.2pt}\selectfont\textcolor{dropRed}{({#1})}}}
\newcommand{\modelicon}[1]{\hspace{0.35em}\raisebox{-0.2ex}{\includegraphics[height=1.6ex]{icons/#1.pdf}}}

\newtcolorbox[auto counter]{takeaway}[1][]{
  enhanced,
  colback=tkCream,
  colframe=tkBorder,
  boxrule=0.6pt,
  arc=6pt,
  left=7pt, right=7pt, top=3.5pt, bottom=5pt,
  coltitle=tkInk,
  attach boxed title to top left={xshift=8pt, yshift*=-\tcboxedtitleheight/2},
  boxed title style={
    colback=tkPill,
    colframe=tkBorder,
    boxrule=0.6pt,
    arc=4pt,
    left=5pt, right=6pt, top=1.5pt, bottom=1.5pt,
  },
  title={\bfseries\small \textcolor{tkAccent}{\faLightbulb[regular]}\hspace{0.4em}Takeaway~\thetcbcounter},
  before skip=9pt, after skip=6pt,
  #1
}

\newtcolorbox{apptoc}{
  enhanced,
  colback=appBg,
  colframe=appBar!80!black,
  boxrule=0.7pt,
  arc=3pt,
  left=10pt, right=10pt, top=7pt, bottom=7pt,
  title={\bfseries\normalsize Appendix Contents},
  colbacktitle=appBar,
  coltitle=white,
  toptitle=4pt, bottomtitle=4pt,
}

\newtcolorbox[auto counter]{appbox}[2][]{
  enhanced,
  colback=appBg,
  colframe=appBar!75!black,
  colbacktitle=appBar,
  coltitle=white,
  fonttitle=\bfseries\small,
  fontupper=\normalsize,
  before upper={\raggedright},
  title={Box~\thetcbcounter: #2},
  boxrule=0.65pt,
  arc=3pt,
  left=8pt, right=8pt, top=6pt, bottom=6pt,
  toptitle=3.5pt, bottomtitle=3.5pt,
  before skip=4pt, after skip=6pt,
  #1
}

\newcommand{\apptocsec}[2]{%
  \noindent\hyperref[#1]{\textbf{\textcolor{appBar}{Appendix~\ref*{#1}}\hspace{0.55em}\textcolor{tkInk}{#2}}}%
  \hspace{0.4em}\dotfill\hspace{0.4em}\hyperref[#1]{\textbf{\textcolor{appBar}{\pageref*{#1}}}}\par\vspace{1.8pt}%
}
\newcommand{\apptocsub}[2]{%
  \noindent\hspace*{1.8em}\hyperref[#1]{{\small\textbf{\textcolor{appBar!80!black}{\ref*{#1}}}\hspace{0.5em}\textcolor{tkInk}{#2}}}%
  \hspace{0.4em}\dotfill\hspace{0.4em}\hyperref[#1]{{\small\textcolor{tkInk}{\pageref*{#1}}}}\par\vspace{0.9pt}%
}

\title{\textsc{InfraMaint}: Can Coding Agents Maintain Low-Resource AI Infrastructure?}

\author{
  \bfseries Jiawei Liu$^{1,2}$\thanks{Equal contribution.}, \enspace
  Can Chen$^{1}${\color{darkblue}\footnotemark[1]}, \enspace
  Zhuo Li$^{1}$, \enspace
  Yujie Zheng$^{1}$, \enspace
  Shenglin Wang$^{1}$, \enspace
  Jiaqian Wang$^{1}$, \\
  \bfseries Yucong Huang$^{1}$, \enspace
  Keyu Chen$^{1}$, \enspace
  Wentian Qin$^{1}$, \enspace
  Bo Tang$^{3}$, \enspace
  Muning Wen$^{1}$\thanks{Corresponding author.}, \enspace
  Ying Wen$^{1,2}$ \\[3pt]
  {\normalfont\normalsize $^{1}$Shanghai Jiao Tong University \qquad $^{2}$Shanghai Innovation Institute} \\[-1pt]
  {\normalfont\normalsize $^{3}$MemTensor (Shanghai) Technology Co., Ltd} \\[1pt]
  {\normalfont\small\texttt{\{amberwabi2003, ccchencan, muningwen\}@sjtu.edu.cn}}
}

\begin{document}

\raggedbottom

\maketitle

\begin{abstract}
Coding agents have progressed rapidly on GPU-based AI infrastructure, yet their effectiveness on low-resource accelerators such as NPUs remains unclear. Existing benchmarks mostly evaluate isolated kernels or mature GPU repositories, leaving real-world maintenance on these platforms largely unevaluated. Therefore, we introduce \textbf{\benchmark{}}, a repository-level benchmark in the Ascend NPU ecosystem comprising \TaskNum verified tasks across nine repositories and four stack layers. Across eight configurations, agents resolve only 29.0\% of instances on average, with the strongest reaching 34.4\%. Diagnostic analysis reveals sharp cross-layer localization deficits, where supplying oracle edit locations raises resolution by 8.8 percentage points yet still leaves 62.2\% of runs unresolved. Further failure analysis traces these persistent errors to on-device NPU semantics, dispersed multi-file edits, platform build and runtime constraints, and search-heavy exploration. Our evaluation framework and agent runner are publicly available at \url{https://github.com/AesliteC/INFRAMAINT}.
\end{abstract}

\section{Introduction}
\label{sec_introduction}

A growing body of research applies coding agents to increasingly complex AI infrastructure, from kernel generation~\citep{baronio2026kevin,dong2025qimengxpiler} to repository modification~\citep{yang2024sweagent,wang2025openhands}. Yet this progress rests largely on the abundant code and documentation accumulated in mature GPU ecosystems, whereas code models remain fragile in low-resource programming ecosystems~\citep{cassano2024knowledge,chai2025mceval,joel2026lowresource}. Crucially, emerging accelerator platforms are low-resource in a way that cannot be worked around, since the scarcity extends to the devices themselves. We therefore ask \textbf{whether coding agents are ready to maintain low-resource AI infrastructure such as NPUs}.

\begin{figure}[t]
\centering
\includegraphics[width=\columnwidth]{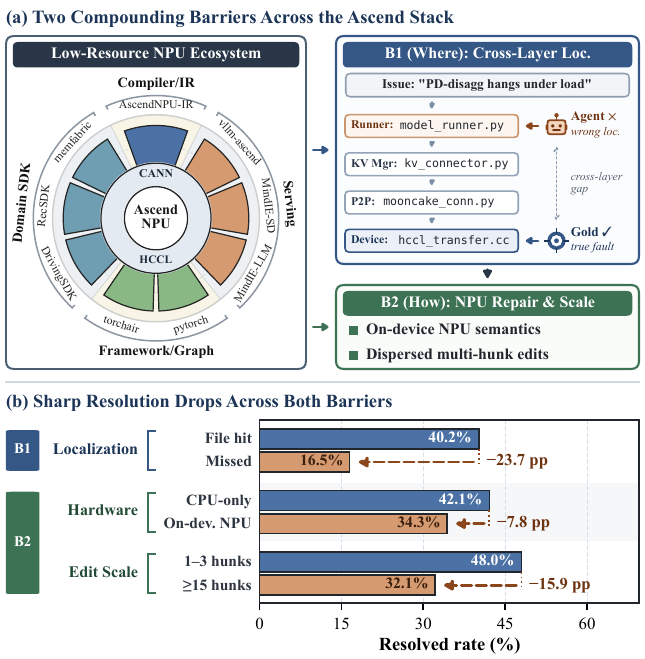}
\caption{Maintenance barriers and failure profile on \benchmark{}. Panel a shows two compounding barriers across four layers and nine repositories of the Ascend stack on low-resource Ascend NPUs, namely cross-layer fault localization in B1 and on-device NPU semantics and dispersed multi-hunk repair in B2. Panel b quantifies the resulting resolution drops across localization, hardware execution, and edit scale.}
\label{fig_teaser}
\end{figure}

Existing benchmarks for AI infrastructure have largely followed two directions. Kernel-oriented work evaluates the generation and optimization of isolated kernels on GPUs, with recent efforts extending to low-resource accelerators~\citep{ouyang2025kernelbench,li2025tritonbench,huang2026realistictritonbench,cao2026ascendkernelgen,wen2026multikernelbench}. Repository-level work evaluates agents in full codebases, from GPU optimization and features to synthetic or curated tasks on low-resource accelerators~\citep{nangia2026isobenchcodingagentsoptimize,yeon2026inferencebench,williams2026sweserve,ding2026phibench,wang-etal-2026-livecannbench,chen2026ascendinfrabench}. The two directions fall short in different ways. Kernel benchmarks specify the operator to be modified, so an agent never has to locate a defect on its own, a step that real-world maintenance cannot skip~\citep{xia2025agentless,chen-etal-2025-locagent,ouyang2025repograph}. Repository-level benchmarks built from real-world issues remain few and GPU-based, since executable repository environments are costly to build~\citep{hu2025repo2run,bouzenia2025executionagent,yang2025swesmith}. GPU findings do not generalize to low-resource platforms, so maintaining them constitutes a separate research problem. Each issue requires localization and repair, which Table~\ref{tab_benchmark_comparison} compares across prior benchmarks.

\begin{table*}[t]
\centering
\small
\setlength{\tabcolsep}{5pt}
\begin{tabular}{@{}lcccccccc@{}}
\toprule
& \multicolumn{3}{c}{Task type} & \multicolumn{3}{c}{Task construction} & \multicolumn{2}{c}{Evaluation} \\
\cmidrule(lr){2-4}\cmidrule(lr){5-7}\cmidrule(lr){8-9}
& & & & & \# Repo-level & & Edit & Repo \\
Benchmark & Bug fix & Perf. & Feature & \# Repos & tasks & Scarce & localization & tests \\
\midrule
\multicolumn{9}{@{}l}{\textit{Kernel-level}} \\
\hspace{0.8em}KernelBench~\citep{ouyang2025kernelbench}                   & \xmark & \cmark & \cmark & --      & -- & \xmark & \xmark & \xmark \\
\hspace{0.8em}TritonBench~\citep{li2025tritonbench}                       & \xmark & \cmark & \cmark & --      & -- & \xmark & \xmark & \xmark \\
\hspace{0.8em}RealisticTritonBench~\citep{huang2026realistictritonbench}  & \xmark & \cmark & \cmark & --      & -- & \xmark & \xmark & \xmark \\
\hspace{0.8em}NPUKernelBench~\citep{cao2026ascendkernelgen}               & \xmark & \cmark & \cmark & --      & -- & \cmark & \xmark & \xmark \\
\hspace{0.8em}MultiKernelBench~\citep{wen2026multikernelbench}            & \xmark & \cmark & \cmark & --      & -- & \cmark & \xmark & \xmark \\
\midrule[0.3pt]
\multicolumn{9}{@{}l}{\textit{Repository-level}} \\
\hspace{0.8em}ISO-Bench~\citep{nangia2026isobenchcodingagentsoptimize}    & \xmark & \cmark & \xmark & 2   & 54     & \xmark & \xmark & \xmark \\
\hspace{0.8em}InferenceBench~\citep{yeon2026inferencebench}               & \xmark & \cmark & \xmark & --  & 4$^*$  & \xmark & \xmark & \xmark \\
\hspace{0.8em}SWE-Serve~\citep{williams2026sweserve}                      & \cmark & \cmark & \cmark & 1   & 53     & \xmark & \cmark & \cmark \\
\hspace{0.8em}$\Phi$-Bench~\citep{ding2026phibench}                       & \xmark & \cmark & \cmark & n/r & 30     & \xmark & \xmark & \xmark \\
\hspace{0.8em}LiveCANNBench~\citep{wang-etal-2026-livecannbench}          & \xmark & \xmark & \xmark & 5   & --     & \cmark & \xmark & \xmark \\
\hspace{0.8em}AscendInfraBench~\citep{chen2026ascendinfrabench}           & \xmark & \cmark & \cmark & 4   & 24$^*$ & \cmark & \cmark & \xmark \\
\rowcolor{oursblue}
\hspace{0.8em}\textbf{\benchmark{}}
& \cmark & \cmark & \cmark
& \textbf{\RepoNum} & \textbf{\TaskNum} & \cmark
& \cmark & \cmark \\
\bottomrule
\end{tabular}
\caption{Comparison of \benchmark{} with related benchmarks. ``Feature'' marks new functionality, ``\# Repo-level tasks'' counts repository-level engineering tasks excluding isolated kernel or masked-line completion items, with an asterisk marking curated tasks not derived from real issues or merged changes, ``Scarce'' denotes low-resource platforms with limited code, docs, and devices, ``Edit localization'' requires locating target code before patching, ``Repo tests'' uses repository regression suites, and a dash marks not applicable.}
\label{tab_benchmark_comparison}
\end{table*}

To enable realistic evaluation, we introduce \benchmark{}, a repository-level benchmark for maintaining low-resource AI infrastructure, which we instantiate in the Ascend NPU ecosystem. \benchmark{} comprises \TaskNum manually verified tasks built from real issues in \RepoNum repositories, spanning four stack layers and covering three maintenance categories, namely bug fixes, feature requests, and performance optimizations. Given only the repository and issue description, agents are evaluated on both edit localization and patch correctness through on-device repository tests.

Across eight configurations, coding agents average only 29.0\% resolution on \benchmark{}, peaking at 34.4\%. As Figure~\ref{fig_teaser} summarizes, cross-layer localization in B1 and hardware-coupled repair in B2 compound to leave current agents unready to maintain low-resource AI infrastructure.

Our contributions and insights are as follows.

\begin{itemize}
    \item We introduce \benchmark{}, a repository-level benchmark for low-resource AI infrastructure built from real NPU maintenance issues, enabling on-device evaluation of both patch correctness and edit localization.

    \item We evaluate diverse coding-agent harnesses and backbone models on \benchmark{} and find that all perform poorly, resolving at most 34.4\% of instances despite emitting applicable patches on nearly every task.

    \item We uncover key insights into why coding agents fail asymmetrically across the infrastructure stack. Compiler tasks hinge primarily on cross-layer localization, whereas framework and serving tasks remain gated by on-device NPU semantics and cross-component coordination.
\end{itemize}

\section{Related Work}

\textbf{General software maintenance benchmarks and agents} were popularized by SWE-bench~\citep{jimenez2024swebench} and expanded across multilingual~\citep{zan2025multiswebench}, performance~\citep{he2026sweperf}, feature~\citep{zhou2026featurebench}, live~\citep{zhang2025swebenchlive,badertdinov2025swerebench}, and audited~\citep{openai2024swebenchverified,aleithan2026swebenchplus} suites. These benchmarks have driven advances in executable environment setup~\citep{hu2025repo2run,bouzenia2025executionagent,yang2025swesmith}, autonomous agents~\citep{yang2024sweagent,zhang2024autocoderover,wang2025openhands}, localization~\citep{xia2025agentless,chen-etal-2025-locagent,ouyang2025repograph}, and failure analysis~\citep{majgaonkar2026behaviour,shi2026finding}, yet focus on mature CPU codebases rather than hardware-coupled AI stacks.

\textbf{Kernel-level AI infrastructure benchmarks} assess whether LLMs can generate and optimize standalone accelerator operators. GPU kernel suites such as KernelBench~\citep{ouyang2025kernelbench}, TritonBench~\citep{li2025tritonbench}, and RealisticTritonBench~\citep{huang2026realistictritonbench} have recently been extended to low-resource accelerators including Ascend NPUs~\citep{cao2026ascendkernelgen,wen2026multikernelbench}, alongside specialized kernel synthesis methods~\citep{baronio2026kevin,dong2025qimengxpiler,zheng2026evokernel}. However, these efforts specify the target operator in advance, leaving cross-layer localization and repository integration outside the task.

\textbf{Repository-level AI infrastructure benchmarks} extend full-codebase evaluation to GPU AI systems, with ISO-Bench~\citep{nangia2026isobenchcodingagentsoptimize}, InferenceBench~\citep{yeon2026inferencebench}, SWE-Serve~\citep{williams2026sweserve}, and $\Phi$-Bench~\citep{ding2026phibench} targeting optimization, serving, and feature tasks. On Ascend NPUs, LiveCANNBench~\citep{wang-etal-2026-livecannbench} synthesizes masked-line tasks in CANN, while AscendInfraBench~\citep{chen2026ascendinfrabench} curates 24 open-ended framework contracts without real issues, bug fixes, or repository tests, leaving low-resource platforms without a real-issue benchmark. Table~\ref{tab_benchmark_comparison} compares \benchmark{} with these AI infrastructure suites.

\section{\benchmark}
\label{sec_benchmark}

\begin{figure*}[htbp]
    \centering
    \includegraphics[width=\linewidth]{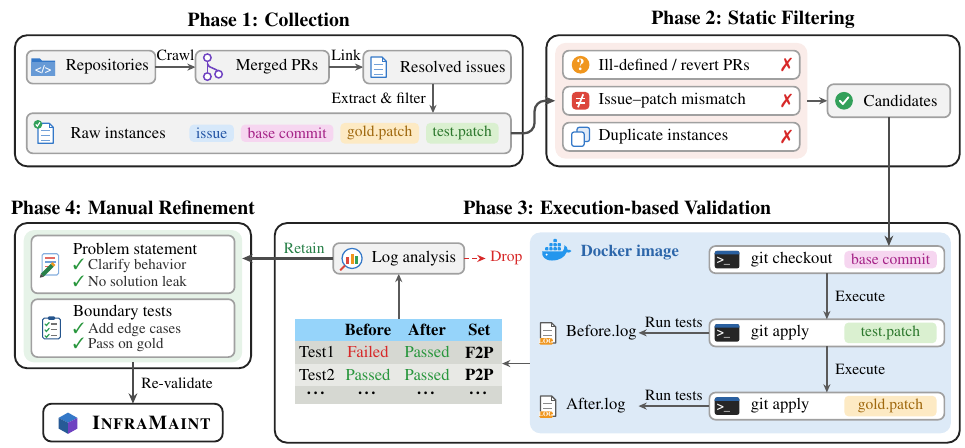}
    \caption{Overview of the \benchmark{} pipeline. We collect real maintenance records from Ascend-related repositories, build reproducible base images, construct executable instances by applying gold patches, and evaluate model-generated patches with regression checks before and after the patch.}
    \label{fig_construction_pipeline}
\end{figure*}

\subsection{Task Formulation}
\label{sec_task_formulation}

Given a real issue description and the repository at its base commit, an agent edits the codebase and produces a patch to resolve the issue. We evaluate each generated patch by applying it and running the instance tests on real devices, reporting the resolved rate as the percentage of instances passing all tests. We also assess localization by comparing the files, modules, and functions edited by the agent against those in the gold patch.

\subsection{Benchmark Construction}
\label{sec_construction}

As shown in Figure~\ref{fig_construction_pipeline}, we construct \benchmark{} through a four-stage pipeline.

\begin{figure}[t]
    \centering
    \includegraphics[width=\columnwidth]{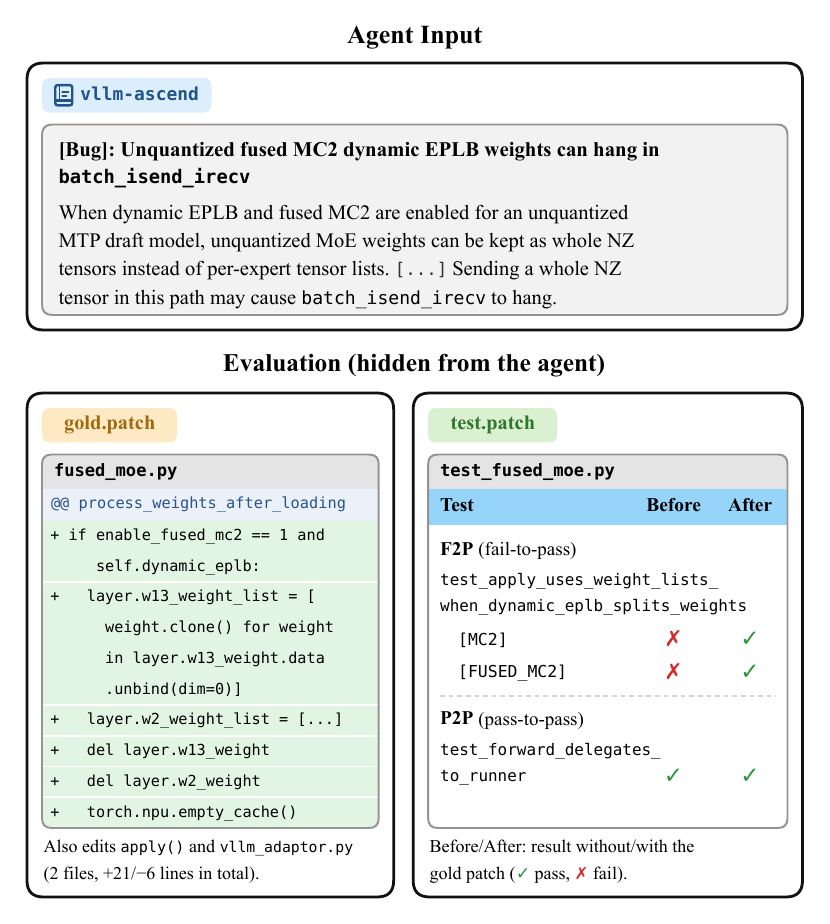}
    \caption{An abridged \benchmark{} instance. The agent sees only the repository and issue, with the gold patch and tests hidden for evaluation.}
    \label{fig_case}
\end{figure}

\paragraph{Collection.}
We collect resolved issues linked to merged pull requests across \RepoNum{} repositories spanning the Ascend AI software stack. Each record provides a gold patch and a test patch, and we retain candidates whose gold patch edits source code and whose test patch is non-empty.

\paragraph{Static filtering.}
We inspect every candidate and filter out noisy records, including ill-defined or low-quality issues, revert or sync pull requests, candidates whose issue conflicts with the gold patch or tests, and duplicates.

\paragraph{Execution-based validation.}
For each candidate, we build a self-contained image for reproducible execution~\citep{hu2025repo2run,bouzenia2025executionagent} and run its tests on real devices before and after applying the gold patch. Fail-to-pass tests from the test patch must fail initially and pass afterward, while existing pass-to-pass tests must pass in both states. We repeat each check three times and discard inconsistent candidates.

\paragraph{Manual refinement.}
Following prior benchmark verification efforts~\citep{openai2024swebenchverified,aleithan2026swebenchplus}, we inspect each candidate to clarify underspecified problem statements, remove implementation-specific assertions, add boundary checks, and discard unfixable cases. Clarifications remain grounded in the original issue and pull request without leaking the solution, and revised instances are re-validated across three runs.

Overall, this pipeline yields \TaskNum{} verified instances across \RepoNum{} repositories, with at least 10 instances per repository, and retains execution logs for each instance. Figure~\ref{fig_case} shows a representative instance whose gold patch and tests remain hidden from the agent and are used only for evaluation.

\subsection{Statistics}
\label{sec_statistics}

\begin{figure}[t]
    \centering
    \includegraphics[width=\columnwidth]{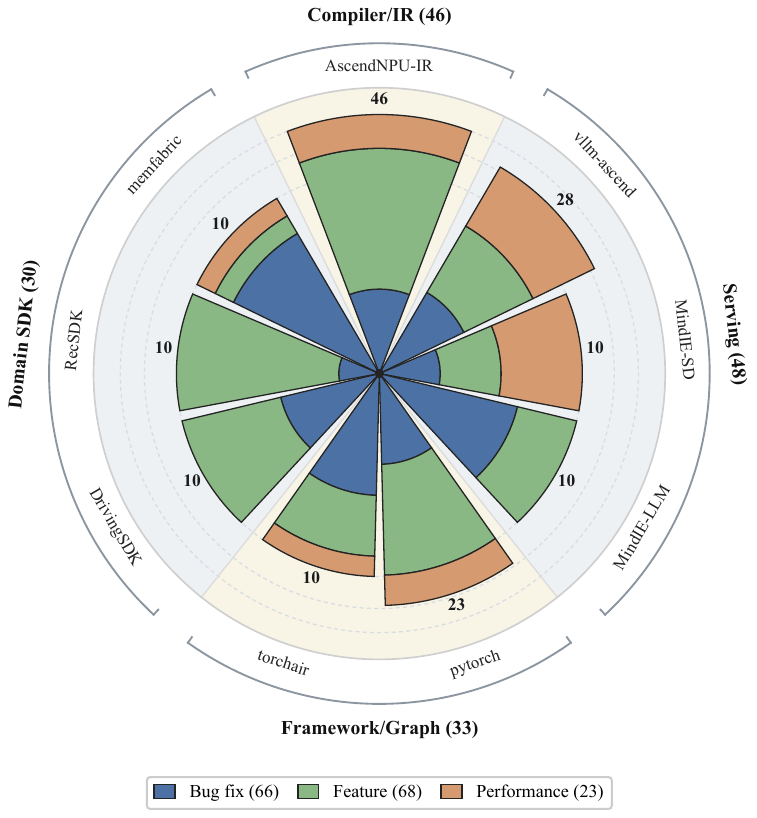}
    \caption{Composition of \benchmark{} across all \TaskNum{} instances, with the \RepoNum{} repositories grouped by stack layer and split by maintenance category.}
    \label{fig_composition}
\end{figure}

\begin{figure}[t]
    \centering
    \includegraphics[width=\columnwidth]{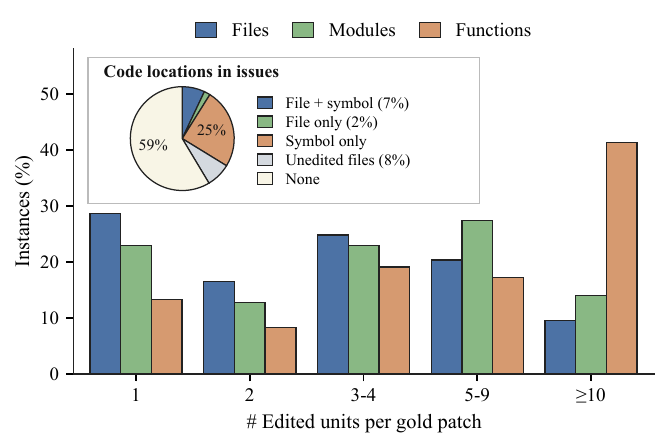}
    \caption{Edit scope of gold patches across implementation files, modules, and functions, with the inset showing mutually exclusive code locations mentioned in problem statements.}
    \label{fig_scope_clues}
\end{figure}

\begin{table}[t]
\centering
\small
\setlength{\tabcolsep}{4.5pt}
\begin{tabular}{@{}llrrr@{}}
\toprule
\multicolumn{2}{@{}l}{\textbf{Attribute}} & \textbf{Mean} & \textbf{Median} & \textbf{Max} \\
\midrule
Issue & \# Words & 241 & 96 & 2{,}804 \\
\midrule[0.3pt]
\multirow{2}{*}{Codebase} & \# Files & 1{,}361 & 1{,}304 & 3{,}312 \\
 & \# Lines (K) & 303 & 283 & 744 \\
\midrule[0.3pt]
\multirow{3}{*}{Gold patch} & \# Lines & 341 & 99 & 9{,}860 \\
 & \# Files & 4.4 & 3 & 39 \\
 & \# Functions & 14.0 & 7 & 176 \\
\midrule[0.3pt]
Tests & \# Cases & 8.5 & 2 & 194 \\
\bottomrule
\end{tabular}
\caption{Statistics of \benchmark{} across all \TaskNum{} instances, covering source files at the base commit and implementation files in gold patches.}
\label{tab_statistics}
\end{table}

Table~\ref{tab_statistics} summarizes \benchmark{}, and Figure~\ref{fig_composition} details its composition across all \TaskNum{} instances from December 2023 to November 2026. The benchmark spans four layers of the Ascend stack across feature requests, bug fixes, and performance optimizations, covering problems from compiler lowering to distributed serving and memory management. It comprises 69 pure C++, 67 pure Python, and 21 mixed patches, while 86 instances require NPU execution and 71 run on CPU.

Each instance poses a repository-level maintenance task with wide scale variation. Base repositories average 303K lines across 1{,}361 files, and gold patches edit a median of 3 files and 7 functions while reaching up to 9{,}860 lines across 39 files, with 71.3\% spanning multiple files as shown in Figure~\ref{fig_scope_clues}. Beyond Python-only suites such as SWE-bench~\citep{jimenez2024swebench} and CPU-based multilingual suites such as Multi-SWE-bench~\citep{zan2025multiswebench}, \benchmark{} pairs real-device execution with heavy C++ edits, which account for 63.2\% of edited lines versus 36.8\% for Python.

Problem statements specify expected behavior rather than code edits, as shown in the inset of Figure~\ref{fig_scope_clues}. Overall, 66.2\% of issues provide no gold code clue, including 58.6\% naming no code location and 7.6\% referencing only unedited files. Only 33.8\% mention an edited file or symbol, requiring agents to localize target code autonomously.

\section{Experiments}
\label{sec_experiments}

\subsection{Experimental Setup}
\label{sec_setup}

\paragraph{Evaluated agents.}
We evaluate eight agent configurations combining the \emph{Codex}, \emph{DeepSeekHarness} (DSH), and \emph{Claude Code} harnesses with \emph{DeepSeek-V4.1-Flash}, \emph{Qwen3.8-Max}, \emph{GPT-6.1-sol}, and \emph{GPT-6-astra}, each operating in an autonomous tool-use loop~\citep{yang2024sweagent,wang2025openhands}. Every trajectory uses default decoding under a unified one-million effective token budget, with generated patches built and tested on real Ascend 910B devices inside isolated containers.

\paragraph{Settings.}
Under the \emph{Raw} setting, agents receive only the base repository and issue description. Under \emph{Oracle location}, we additionally reveal the gold-edited implementation files and symbols, isolating repair from fault localization.

\paragraph{Evaluation metrics.}
\emph{Repair} is measured by the \emph{resolved rate}, counting patches that apply cleanly and pass all on-device fail-to-pass and pass-to-pass tests constructed in Section~\ref{sec_construction}. \emph{Localization} compares each patch's edited implementation files, modules, and functions against gold edits using \emph{precision} and \emph{recall} at each granularity, and marks an instance \emph{localized} when all gold targets at that granularity are covered. Rate differences are reported in percentage points, denoted pp.

\paragraph{Research questions.}
We ask four questions. \textbf{RQ1.} How well do current coding agents maintain low-resource AI infrastructure? \textbf{RQ2.} How accurately do agents localize faults across stack layers? \textbf{RQ3.} To what extent does removing the localization barrier resolve failures? \textbf{RQ4.} What factors govern persistent agent failures?

\begin{table*}[t]
\centering
\footnotesize
\setlength{\tabcolsep}{3.4pt}
\renewcommand{\arraystretch}{1.14}
\begin{tabular}{@{}llccccc>{\columncolor{white}}p{0pt}cccc>{\columncolor{white}}p{0pt}c}
\toprule
 & & \multicolumn{5}{c}{Resolved (\%)} & & \multicolumn{4}{c}{Localization (\%)} & & Cost \\
\cmidrule(lr){3-7}\cmidrule(lr){9-12}\cmidrule(lr){14-14}
 & & & & & & & & \multicolumn{2}{c}{File} & \multicolumn{2}{c}{Func.} & & \\
\cmidrule(lr){9-10}\cmidrule(lr){11-12}
Model & Agent & Overall & Bug & Perf. & Feat. & Patch & & Prec. & Rec. & Prec. & Rec. & & Tokens \\
\midrule
DeepSeek-V4.1-Flash\modelicon{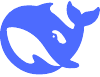} & Claude Code & \cellcolor{ovBlue!34}\textbf{34.4} & \cellcolor{ovBlue!34}\textbf{37.9} & \cellcolor{ovBlue!4}13.0 & \cellcolor{ovBlue!34}\textbf{38.2} & \cellcolor{ovBlue!28}\underline{99.4} & & \cellcolor{ovBlue!34}\textbf{74.3} & \cellcolor{ovBlue!34}\textbf{71.3} & \cellcolor{ovBlue!23}48.4 & \cellcolor{ovBlue!28}\underline{47.6} & & \cellcolor{ovBlue!4}333K \\
DeepSeek-V4.1-Flash\modelicon{deepseek} & DSH         & \cellcolor{ovBlue!22}\underline{31.2} & \cellcolor{ovBlue!17}30.3 & \cellcolor{ovBlue!27}\underline{26.1} & \cellcolor{ovBlue!26}\underline{33.8} & \cellcolor{ovBlue!34}\textbf{100.0} & & \cellcolor{ovBlue!11}68.2 & \cellcolor{ovBlue!22}\underline{70.0} & \cellcolor{ovBlue!12}44.1 & \cellcolor{ovBlue!34}\textbf{48.4} & & \cellcolor{ovBlue!8}315K \\
GPT-6-astra\modelicon{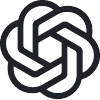}           & Codex       & \cellcolor{ovBlue!16}29.3 & \cellcolor{ovBlue!34}\textbf{37.9} & \cellcolor{ovBlue!19}21.7 & \cellcolor{ovBlue!7}23.5 & \cellcolor{ovBlue!34}\textbf{100.0} & & \cellcolor{ovBlue!25}72.0 & \cellcolor{ovBlue!5}68.2 & \cellcolor{ovBlue!34}\textbf{52.4} & \cellcolor{ovBlue!6}44.8 & & \cellcolor{ovBlue!34}\textbf{194K} \\
DeepSeek-V4.1-Flash\modelicon{deepseek} & Codex       & \cellcolor{ovBlue!11}28.0 & \cellcolor{ovBlue!4}24.2 & \cellcolor{ovBlue!34}\textbf{30.4} & \cellcolor{ovBlue!20}30.9 & \cellcolor{ovBlue!28}\underline{99.4} & & \cellcolor{ovBlue!31}\underline{73.6} & \cellcolor{ovBlue!5}68.2 & \cellcolor{ovBlue!19}46.7 & \cellcolor{ovBlue!26}47.4 & & \cellcolor{ovBlue!12}295K \\
Qwen3.8-Max\modelicon{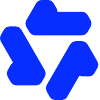}             & Codex       & \cellcolor{ovBlue!11}28.0 & \cellcolor{ovBlue!27}\underline{34.8} & \cellcolor{ovBlue!12}17.4 & \cellcolor{ovBlue!9}25.0 & \cellcolor{ovBlue!34}\textbf{100.0} & & \cellcolor{ovBlue!24}71.7 & \cellcolor{ovBlue!22}\underline{70.0} & \cellcolor{ovBlue!19}46.8 & \cellcolor{ovBlue!28}\underline{47.6} & & \cellcolor{ovBlue!29}216K \\
GPT-6.1-sol\modelicon{openai}           & Codex       & \cellcolor{ovBlue!11}28.0 & \cellcolor{ovBlue!24}33.3 & \cellcolor{ovBlue!34}\textbf{30.4} & \cellcolor{ovBlue!4}22.1 & \cellcolor{ovBlue!34}\textbf{100.0} & & \cellcolor{ovBlue!21}70.7 & \cellcolor{ovBlue!19}69.7 & \cellcolor{ovBlue!32}\underline{51.8} & \cellcolor{ovBlue!16}46.1 & & \cellcolor{ovBlue!31}\underline{207K} \\
Qwen3.8-Max\modelicon{qwen}             & DSH         & \cellcolor{ovBlue!7}26.8 & \cellcolor{ovBlue!8}25.8 & \cellcolor{ovBlue!19}21.7 & \cellcolor{ovBlue!18}29.4 & \cellcolor{ovBlue!22}98.7 & & \cellcolor{ovBlue!4}66.2 & \cellcolor{ovBlue!4}68.1 & \cellcolor{ovBlue!9}43.1 & \cellcolor{ovBlue!4}44.5 & & \cellcolor{ovBlue!18}268K \\
Qwen3.8-Max\modelicon{qwen}             & Claude Code & \cellcolor{ovBlue!4}26.1 & \cellcolor{ovBlue!8}25.8 & \cellcolor{ovBlue!19}21.7 & \cellcolor{ovBlue!15}27.9 & \cellcolor{ovBlue!4}96.8 & & \cellcolor{ovBlue!18}70.1 & \cellcolor{ovBlue!34}\textbf{71.3} & \cellcolor{ovBlue!4}41.2 & \cellcolor{ovBlue!16}46.1 & & \cellcolor{ovBlue!26}232K \\
\midrule
\multicolumn{2}{@{}l}{Mean} & 29.0 & 31.2 & 22.8 & 28.9 & 99.3 & & 70.9 & 69.6 & 46.8 & 46.6 & & 257K \\
\bottomrule
\end{tabular}
\caption{\textbf{RQ1 main results on \benchmark{} under the raw setting.} Single-run resolved, non-empty patch, and localization rates alongside mean effective tokens across 157 instances. Darker blue indicates stronger performance, where lower token cost is better. Best and second-best values per column are \textbf{bold} and \underline{underlined}.}
\label{tab_rq1_main}
\end{table*}

\subsection{RQ1. Current Agents Maintain NPU Infrastructure Poorly}
\label{sec_rq1}

Table~\ref{tab_rq1_main} shows uniformly low resolution across all eight configurations, averaging 29.0\% and ranging from 26.1\% to 34.4\% for Claude Code with DeepSeek-V4.1-Flash. This narrow 8.3 pp band across harnesses and backbones reflects intrinsic benchmark difficulty rather than a single-harness artifact. Although agents emit non-empty patches on nearly every instance while consuming 257K effective tokens on average, over two-thirds fail on-device verification.

Low resolution persists across task categories, averaging 31.2\% on bug fixes, 28.9\% on feature requests, and 22.8\% on performance optimizations, confirming that this capability gap spans the entire maintenance spectrum.

\begin{takeaway}
Across all harnesses and backbones, coding agents generate patches on nearly every \benchmark{} task yet resolve only a minority, exposing a wide capability gap in maintaining low-resource AI infrastructure.
\end{takeaway}

\begin{figure}[t]
\centering
\includegraphics[width=\columnwidth]{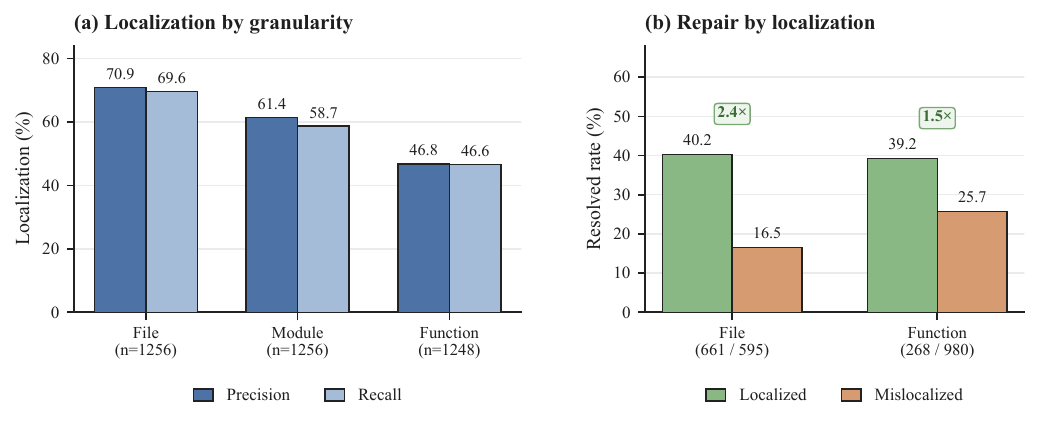}
\caption{\textbf{RQ2 localization analysis.} (a) Localization precision and recall degrade steadily from file to module to function granularity across all eight configurations over 1,256 file and module evaluations and 1,248 function-eligible evaluations. (b) Resolved rates rise sharply on localized instances compared with mislocalized ones at both file and function granularity.}
\label{fig_rq2_localization}
\end{figure}

\subsection{RQ2. Localization Degrades Sharply and Tracks Repair Success}
\label{sec_rq2}

Figure~\ref{fig_rq2_localization}a shows that localization degrades sharply with finer granularity across all 1,256 raw trajectories. Averaged across configurations, recall drops by 10.9 pp from file to module level and by 23.0 pp to the function level, while precision declines by 24.1 pp over the same transition. Agents frequently reach the right file yet struggle to pinpoint the exact target functions, especially since 71.3\% of gold patches span multiple files.

Repair outcomes closely track localization accuracy. As shown in Figure~\ref{fig_rq2_localization}b, localized instances achieve 2.4$\times$ the resolved rate of mislocalized ones at the file level and 1.5$\times$ at the function level. Cross-layer symptoms help explain why localization falters, as issue descriptions often report surface failures at the user or framework layer while the gold fix resides several layers below in hardware-specific code. Because this observational association could still reflect underlying task difficulty, we isolate the causal role of localization next.

\begin{takeaway}
Localization accuracy degrades sharply from file to function granularity, and repair success strongly accompanies accurate fault localization across stack layers.
\end{takeaway}

\begin{figure*}[htbp]
\centering
\includegraphics[width=\textwidth]{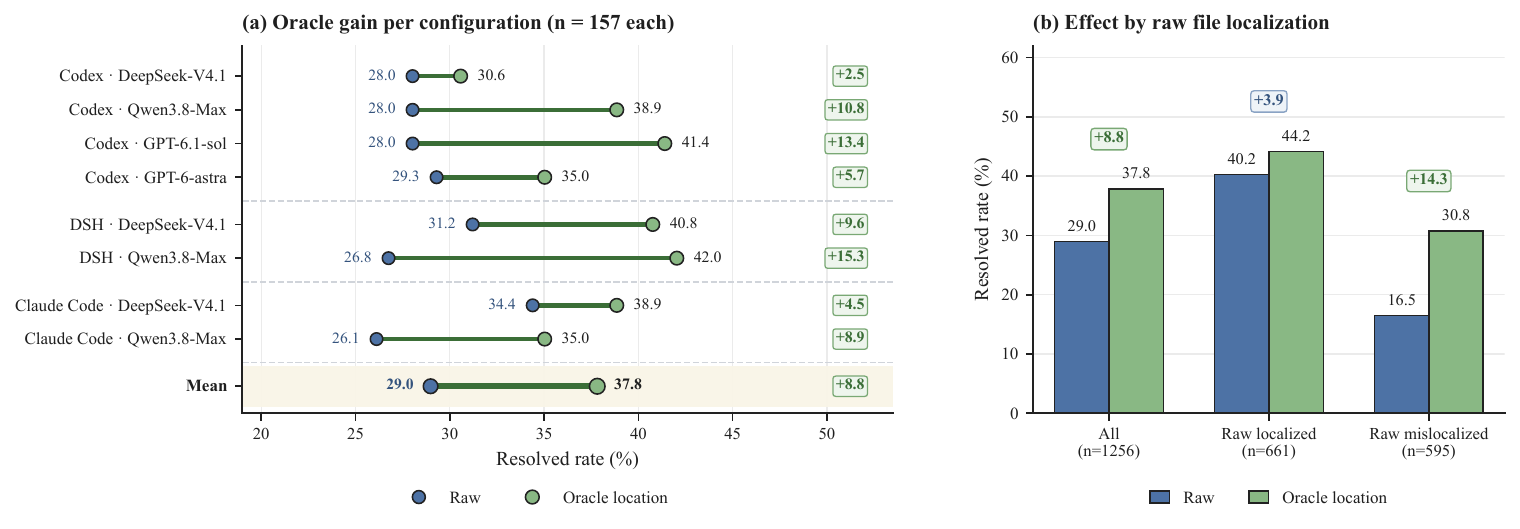}
\caption{\textbf{RQ3 breakdown of oracle gains.} (a) Providing gold edit locations raises the resolved rate on all eight configurations and lifts the overall mean by 8.8 pp. (b) Gains concentrate overwhelmingly on the 595 instances mislocalized in the raw setting with a 14.3 pp increase, whereas the 661 already localized instances rise by only 3.9 pp.}
\label{fig_rq3_oracle}
\end{figure*}

\subsection{RQ3. Oracle Localization Recovers Failures, Yet Most Remain Unresolved}
\label{sec_rq3}

To separate localization errors from intrinsic task difficulty, we follow localization-focused diagnostic paradigms~\citep{xia2025agentless,chen-etal-2025-locagent,shi2026finding} and evaluate agents under the oracle location setting. As shown in Figure~\ref{fig_rq3_oracle}a, oracle localization improves all eight configurations and raises the mean resolved rate by 8.8 pp, with notable gains of 15.3 pp on DSH with Qwen3.8-Max, 13.4 pp on Codex with GPT-6.1-sol, and 10.8 pp on Codex with Qwen3.8-Max.

Figure~\ref{fig_rq3_oracle}b traces these gains by partitioning all 1,256 pairs according to raw-setting file localization. Oracle locations lift resolution by only 3.9 pp on already localized instances versus 14.3 pp on mislocalized ones, confirming that localization errors causally drive a substantial share of raw-setting failures. Yet removing the localization barrier does not close the gap. Previously mislocalized instances still trail already localized ones by 13.4 pp, and 62.2\% of all oracle trajectories remain unresolved.

\begin{takeaway}
Oracle localization causally recovers substantial failures on previously mislocalized instances, yet most tasks remain unresolved and a wide residual gap persists, showing that localization alone cannot explain agent failure.
\end{takeaway}

\subsection{RQ4. Hardware Semantics and Execution Barriers Govern Agent Failures}
\label{sec_rq4}

To explain failures beyond localization, we analyze raw and oracle trajectories across task attributes, time periods, execution outcomes, token budgets, and interaction patterns.

\begin{table*}[t]
\centering
\scriptsize
\setlength{\tabcolsep}{2.9pt}
\renewcommand{\arraystretch}{1.14}
\begin{tabular}{@{}lrcccc>{\columncolor{white}}p{0pt}cc>{\columncolor{white}}p{0pt}cc>{\columncolor{white}}p{1.5pt}ccc}
\toprule
 & & \multicolumn{4}{c}{Codex} & & \multicolumn{2}{c}{DSH} & & \multicolumn{2}{c}{Claude Code} & & \multicolumn{3}{c}{Pooled} \\
\cmidrule(lr){3-6}\cmidrule(lr){8-9}\cmidrule(lr){11-12}\cmidrule(lr){14-16}
Group & $n$ & DS-4.1 & Qwen & GPT-6.1 & GPT-6a & & DS-4.1 & Qwen & & DS-4.1 & Qwen & & Raw & Ora. & F.Rec. \\
\midrule
\rowcolor{grpBg}\multicolumn{16}{@{}l}{\textbf{Stack Layer}} \\
\hspace{0.45em}Compiler/IR & 46 & \cellcolor{ovBlue!19}\textbf{34.8} & \cellcolor{ovBlue!23}\textbf{39.1} & \cellcolor{ovBlue!18}32.6 & \cellcolor{ovBlue!21}\textbf{37.0} & & \cellcolor{ovBlue!24}\textbf{41.3} & \cellcolor{ovBlue!18}\textbf{32.6} & & \cellcolor{ovBlue!32}\textbf{52.2} & \cellcolor{ovBlue!12}23.9 & & \cellcolor{ovBlue!34}\textbf{36.7} & \cellcolor{ovBlue!34}\textbf{51.9}\oragain{+15.2} & \cellcolor{ovBlue!10}41.8 \\
\hspace{0.45em}Serving & 48 & \cellcolor{ovBlue!15}29.2 & \cellcolor{ovBlue!12}25.0 & \cellcolor{ovBlue!12}25.0 & \cellcolor{ovBlue!12}25.0 & & \cellcolor{ovBlue!17}31.2 & \cellcolor{ovBlue!12}25.0 & & \cellcolor{ovBlue!14}27.1 & \cellcolor{ovBlue!14}27.1 & & \cellcolor{ovBlue!11}26.8 & \cellcolor{ovBlue!11}34.6\oragain{+7.8} & \cellcolor{ovBlue!16}46.7 \\
\hspace{0.45em}Framework/Graph & 33 & \cellcolor{ovBlue!16}30.3 & \cellcolor{ovBlue!8}18.2 & \cellcolor{ovBlue!21}\textbf{36.4} & \cellcolor{ovBlue!18}33.3 & & \cellcolor{ovBlue!10}21.2 & \cellcolor{ovBlue!8}18.2 & & \cellcolor{ovBlue!14}27.3 & \cellcolor{ovBlue!12}24.2 & & \cellcolor{ovBlue!9}26.1 & \cellcolor{ovBlue!4}29.5\oragain{+3.4} & \cellcolor{ovBlue!9}41.4 \\
\hspace{0.45em}Domain SDK & 30 & \cellcolor{ovBlue!4}13.3 & \cellcolor{ovBlue!14}26.7 & \cellcolor{ovBlue!6}16.7 & \cellcolor{ovBlue!9}20.0 & & \cellcolor{ovBlue!14}26.7 & \cellcolor{ovBlue!16}30.0 & & \cellcolor{ovBlue!14}26.7 & \cellcolor{ovBlue!16}\textbf{30.0} & & \cellcolor{ovBlue!4}23.8 & \cellcolor{ovBlue!5}30.4\oragain{+6.7} & \cellcolor{ovBlue!34}\textbf{59.2} \\
\addlinespace[3pt]
\rowcolor{grpBg}\multicolumn{16}{@{}l}{\textbf{Device Execution}} \\
\hspace{0.45em}CPU-only & 71 & \cellcolor{ovBlue!16}\textbf{29.6} & \cellcolor{ovBlue!18}\textbf{32.4} & \cellcolor{ovBlue!15}\textbf{28.2} & \cellcolor{ovBlue!17}\textbf{31.0} & & \cellcolor{ovBlue!18}\textbf{32.4} & \cellcolor{ovBlue!14}\textbf{26.8} & & \cellcolor{ovBlue!22}\textbf{38.0} & \cellcolor{ovBlue!10}21.1 & & \cellcolor{ovBlue!18}\textbf{29.9} & \cellcolor{ovBlue!21}\textbf{42.1}\oragain{+12.1} & \cellcolor{ovBlue!13}44.3 \\
\hspace{0.45em}On-device NPU & 86 & \cellcolor{ovBlue!14}26.7 & \cellcolor{ovBlue!12}24.4 & \cellcolor{ovBlue!15}27.9 & \cellcolor{ovBlue!15}27.9 & & \cellcolor{ovBlue!16}30.2 & \cellcolor{ovBlue!14}26.7 & & \cellcolor{ovBlue!17}31.4 & \cellcolor{ovBlue!16}\textbf{30.2} & & \cellcolor{ovBlue!14}28.2 & \cellcolor{ovBlue!10}34.3\oragain{+6.1} & \cellcolor{ovBlue!19}\textbf{48.4} \\
\addlinespace[3pt]
\rowcolor{grpBg}\multicolumn{16}{@{}l}{\textbf{Edited Hunks}} \\
\hspace{0.45em}1--3 & 50 & \cellcolor{ovBlue!17}\textbf{32.0} & \cellcolor{ovBlue!22}\textbf{38.0} & \cellcolor{ovBlue!19}\textbf{34.0} & \cellcolor{ovBlue!19}\textbf{34.0} & & \cellcolor{ovBlue!17}32.0 & \cellcolor{ovBlue!15}28.0 & & \cellcolor{ovBlue!28}\textbf{46.0} & \cellcolor{ovBlue!13}26.0 & & \cellcolor{ovBlue!27}\textbf{33.8} & \cellcolor{ovBlue!29}\textbf{48.0}\oragain{+14.2} & \cellcolor{ovBlue!24}\textbf{52.1} \\
\hspace{0.45em}4--14 & 70 & \cellcolor{ovBlue!14}27.1 & \cellcolor{ovBlue!13}25.7 & \cellcolor{ovBlue!14}27.1 & \cellcolor{ovBlue!14}27.1 & & \cellcolor{ovBlue!15}28.6 & \cellcolor{ovBlue!16}\textbf{30.0} & & \cellcolor{ovBlue!16}30.0 & \cellcolor{ovBlue!15}\textbf{28.6} & & \cellcolor{ovBlue!14}28.0 & \cellcolor{ovBlue!9}33.6\oragain{+5.5} & \cellcolor{ovBlue!17}47.3 \\
\hspace{0.45em}$\geq 15$ & 37 & \cellcolor{ovBlue!12}24.3 & \cellcolor{ovBlue!8}18.9 & \cellcolor{ovBlue!10}21.6 & \cellcolor{ovBlue!14}27.0 & & \cellcolor{ovBlue!20}\textbf{35.1} & \cellcolor{ovBlue!8}18.9 & & \cellcolor{ovBlue!14}27.0 & \cellcolor{ovBlue!10}21.6 & & \cellcolor{ovBlue!5}24.3 & \cellcolor{ovBlue!7}32.1\oragain{+7.8} & \cellcolor{ovBlue!4}37.8 \\
\addlinespace[3pt]
\rowcolor{grpBg}\multicolumn{16}{@{}l}{\textbf{Issue Code Clues}} \\
\hspace{0.45em}Mentions file/symbol & 53 & \cellcolor{ovBlue!19}\textbf{34.0} & \cellcolor{ovBlue!18}\textbf{32.1} & \cellcolor{ovBlue!16}\textbf{30.2} & \cellcolor{ovBlue!18}\textbf{32.1} & & \cellcolor{ovBlue!18}\textbf{32.1} & \cellcolor{ovBlue!15}\textbf{28.3} & & \cellcolor{ovBlue!20}\textbf{35.8} & \cellcolor{ovBlue!18}\textbf{32.1} & & \cellcolor{ovBlue!23}\textbf{32.1} & \cellcolor{ovBlue!12}35.1\oragain{+3.1} & \cellcolor{ovBlue!23}\textbf{51.7} \\
\hspace{0.45em}Unedited / None & 104 & \cellcolor{ovBlue!12}25.0 & \cellcolor{ovBlue!13}26.0 & \cellcolor{ovBlue!14}26.9 & \cellcolor{ovBlue!15}27.9 & & \cellcolor{ovBlue!17}30.8 & \cellcolor{ovBlue!13}26.0 & & \cellcolor{ovBlue!19}33.7 & \cellcolor{ovBlue!11}23.1 & & \cellcolor{ovBlue!12}27.4 & \cellcolor{ovBlue!17}\textbf{39.2}\oragain{+11.8} & \cellcolor{ovBlue!13}43.9 \\
\bottomrule
\end{tabular}
\caption{\textbf{RQ4 task characteristics across 157 instances and eight configurations.} Per-configuration raw resolved rates appear alongside pooled raw resolution, oracle resolution with green pp gains, and macro function recall over 156 function-eligible instances. \textit{Device Execution} separates CPU-only from NPU tasks, \textit{Edited Hunks} uses empirical quartiles with $Q_{25}{=}3$ and $Q_{75}{=}14$, and \textit{Issue Code Clues} marks gold file or symbol mentions. Darker blue indicates higher values, with group-best entries in \textbf{bold}.}
\label{tab_rq4_breakdown}
\end{table*}

\paragraph{Task characteristics and time.}
Table~\ref{tab_rq4_breakdown} reveals systematic variation across task dimensions. Across stack layers, Domain SDK at 23.8\%, Framework/Graph at 26.1\%, and Serving at 26.8\% trail Compiler/IR at 36.7\%, where MLIR and LIT reproducers tighten verification. Notably, Domain SDK reaches the highest function recall at 59.2\% yet the lowest raw resolution, whereas Compiler/IR has 41.8\% recall yet jumps 15.2 pp to 51.9\% under oracle locations, versus 7.8 pp on Serving, 6.7 pp on Domain SDK, and 3.4 pp on Framework/Graph. Higher layers thus remain gated by hardware semantics and cross-component integration.

Hardware execution shows a consistent divide. CPU-only tasks outperform on-device NPU tasks on seven of eight configurations under raw evaluation at 29.9\% versus 28.2\% and on all eight under oracle evaluation, lifting CPU-only tasks by 12.1 pp versus 6.1 pp on NPU tasks. Across the 18 NPU tasks spanning C++ and Python, oracle locations yield no net gain at 20.8\% versus 22.2\% raw while crashes or hangs hit 10.4\%. Edit dispersion also degrades performance monotonically across hunk quartiles. Moving from one to three hunks to at least fifteen cuts file localization from 66.2\% to 28.7\%, raw resolution by 9.5 pp, oracle resolution by 15.9 pp, and function recall by 14.3 pp. Finally, clue-free tasks lag by 4.7 pp raw yet gain 11.8 pp under oracle versus 3.1 pp for clue-rich tasks, surpassing them at 39.2\% versus 35.1\%.

\begin{figure*}[t]
\centering
\includegraphics[width=\textwidth]{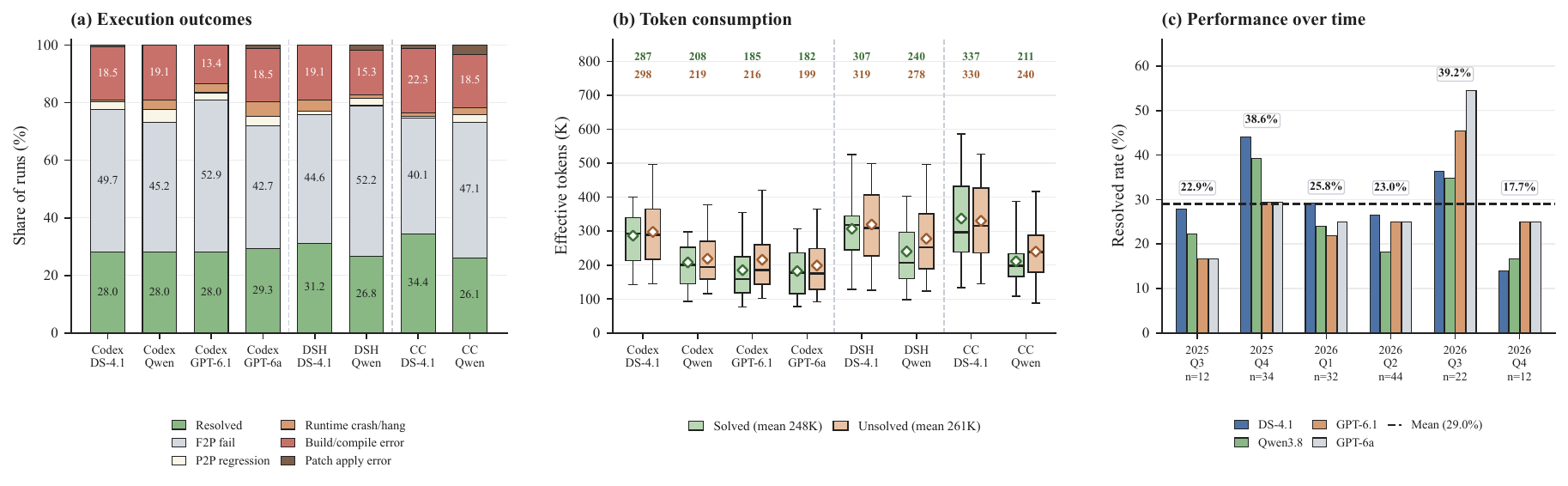}
\caption{\textbf{RQ4 execution outcomes, token cost, and time.} (a) Final evaluation outcomes over 157 instances per configuration across 1,256 raw trajectories. (b) Effective token consumption for solved and unsolved trajectories showing interquartile boxes, medians, 5th to 95th percentile whiskers, and means. (c) Quarterly resolved rates by backbone model across six consecutive quarters from 2025 Q3 to 2026 Q4 alongside pooled quarterly means and the 29.0\% overall mean dashed line.}
\label{fig_rq4_execution_cost_time}
\end{figure*}

Figure~\ref{fig_rq4_execution_cost_time}c tracks quarterly performance from 2025 Q3 through 2026 Q4 by backbone. Within every quarter, all four model families align closely and move in lockstep across time, confirming representative difficulty. Pooled resolution fluctuates around the 29.0\% mean from 17.7\% to 39.2\% without monotonic decay, ruling out severe temporal contamination~\citep{zhang2025swebenchlive,badertdinov2025swerebench}.

\paragraph{Execution outcomes.}
Figure~\ref{fig_rq4_execution_cost_time}a partitions all 1,256 raw runs into six outcomes. Among 892 unresolved runs, 588 fail fail-to-pass tests at 65.9\%, 227 hit build errors at 25.4\%, 33 crash or time out at 3.7\%, 31 cause pass-to-pass regressions, and 13 fail patch application. One-quarter of failed patches never compile, and build plus runtime errors reach 29.1\%, driven by missing CANN headers, broken CMake or Ninja states, invalid operator APIs, and HCCL failures.

\paragraph{Computational cost and trajectory behavior.}
Figure~\ref{fig_rq4_execution_cost_time}b shows higher token usage on unsolved runs in seven of eight configurations, averaging 261K with a 242K median versus 248K and 225K on solved runs, while Codex spends 194K to 295K yet matches peer resolution. Failures thus reflect platform barriers rather than token starvation.

\begin{figure}[t]
\centering
\includegraphics[width=\columnwidth]{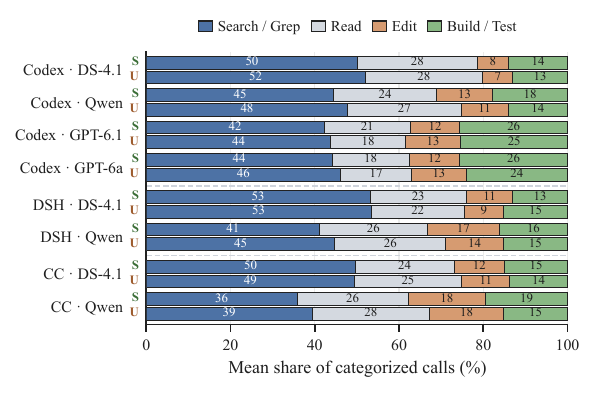}
\caption{\textbf{RQ4 agent trajectory behavior.} Mean per-trajectory shares of categorized Search/Grep, Read, Edit, and Build/Test calls in raw trajectories across all eight configurations for solved runs labeled S and unsolved runs labeled U.}
\label{fig_rq4_behavior}
\end{figure}

Figure~\ref{fig_rq4_behavior} details tool allocation across configurations. Search and grep dominate and occupy a larger share on unsolved runs in seven of eight configurations at 47.1\% versus 45.1\%, whereas solved runs spend more calls on editing at 12.9\% versus 12.0\% and building or testing at 18.3\% versus 17.0\%. Interaction intensity remains comparable at medians of 115.0 versus 110.5 responses and 6.0 edit-check cycles. Echoing general coding-agent analyses~\citep{majgaonkar2026behaviour}, failed runs burn effort in search-heavy loops without converging. Appendix~\ref{app_case_study} illustrates these cross-layer, NPU-semantic, and multi-hunk failures through three case studies.

\begin{takeaway}
Persistent failures stem from on-device NPU semantics, dispersed multi-hunk edits, and platform build and runtime barriers across models and quarters. Unsolved runs exhaust ample budgets in non-convergent search loops, motivating hardware-aware localization and integrated on-device verification.
\end{takeaway}

\section{Conclusion}
\label{sec_conclusion}

We introduced \benchmark{}, a repository-level benchmark of \TaskNum verified maintenance tasks across \RepoNum repositories and four software stack layers in the Ascend NPU ecosystem. Our evaluation across eight agent configurations shows that current coding agents are not yet ready to maintain low-resource AI infrastructure, resolving only 29.0\% of instances on average. Beyond cross-layer fault localization, persistent failures stem from hardware-specific NPU semantics, dispersed multi-file edits, platform build and runtime barriers, and search-heavy exploration, showing that neither oracle locations nor larger token budgets alone suffice. Advancing coding agents for emerging accelerators will therefore require hardware-aware localization, integrated on-device feedback, and coordinated cross-language repair, and we hope \benchmark{} guides progress toward reliable infrastructure maintenance.

\newpage

\section*{Limitations}

We highlight two primary limitations of the current study alongside actionable paths forward. First, \benchmark{} instantiates low-resource AI infrastructure within the Ascend NPU ecosystem, chosen as a representative emerging accelerator with a full open-source stack from compiler IR to serving. While absolute agent performance may vary across other non-GPU platforms with distinct intermediate representations and runtime interfaces, our four-stage collection, execution-validation, and manual refinement pipeline is hardware-agnostic and can be transferred to additional low-resource accelerators with modest engineering effort. Second, evaluating patch correctness through repository regression tests augmented during manual auditing may still miss undocumented hardware edge cases, and patch-based localization can undercount semantically valid fixes that edit alternative locations. Mature techniques from general software engineering, including automated test generation and augmentation~\citep{alshahwan2024automated,yu-etal-2025-utboost} as well as formal translation validation~\citep{lopes2021alive2}, offer principled ways to tighten test coverage and verify semantic equivalence when adapted to low-resource AI infrastructure.

\section*{Acknowledgments}

This work was partially supported by NSFC (No. 62322603) and the Kunpeng \& Ascend Seed Program. We also thank our colleagues at Shanghai Jiao Tong University for helpful discussions on low-resource AI infrastructure and coding agents.

\bibliography{references}

@inproceedings{jimenez2024swebench,
  title={{SWE}-bench: Can Language Models Resolve Real-world Github Issues?},
  author={Carlos E. Jimenez and John Yang and Alexander Wettig and Shunyu Yao and Kexin Pei and Ofir Press and Karthik R. Narasimhan},
  booktitle={The Twelfth International Conference on Learning Representations},
  year={2024},
  url={https://openreview.net/forum?id=VTF8yNQM66}
}

@article{zheng2026evokernel,
  title={Towards Cold-Start Drafting and Continual Refining: A Value-Driven Memory Approach with Application to NPU Kernel Synthesis},
  author={Yujie Zheng and Zhuo Li and Shengtao Zhang and Hanjing Wang and Junjie Sheng and Jiaqian Wang and Junchi Yan and Weinan Zhang and Ying Wen and Bo Tang and Muning Wen},
  journal={arXiv preprint arXiv:2603.10846},
  year={2026},
  url={https://arxiv.org/abs/2603.10846}
}

@article{ouyang2025kernelbench,
  title={KernelBench: Can LLMs Write Efficient GPU Kernels?},
  author={Anne Ouyang and Simon Guo and Simran Arora and Alex L. Zhang and William Hu and Christopher R{\'e} and Azalia Mirhoseini},
  journal={arXiv preprint arXiv:2502.10517},
  year={2025},
  url={https://arxiv.org/abs/2502.10517}
}

@article{li2025tritonbench,
  title={TritonBench: Benchmarking Large Language Model Capabilities for Generating Triton Operators},
  author={Jianling Li and Shangzhan Li and Zhenye Gao and Qi Shi and Yuxuan Li and Zefan Wang and Jiacheng Huang and Haojie Wang and Jianrong Wang and Xu Han and Zhiyuan Liu and Maosong Sun},
  journal={arXiv preprint arXiv:2502.14752},
  year={2025},
  url={https://arxiv.org/abs/2502.14752}
}

@article{cao2026ascendkernelgen,
  title={AscendKernelGen: A Systematic Study of LLM-Based Kernel Generation for Neural Processing Units},
  author={Xinzi Cao and Jianyang Zhai and Pengfei Li and Zhiheng Hu and Cen Yan and Bingxu Mu and Guanghuan Fang and Bin She and Jiayu Li and Yihan Su and Dongyang Tao and Xiansong Huang and Fan Xu and Feidiao Yang and Yao Lu and Chang-Dong Wang and Yutong Lu and Weicheng Xue and Bin Zhou and Yonghong Tian},
  journal={arXiv preprint arXiv:2601.07160},
  year={2026},
  url={https://arxiv.org/abs/2601.07160}
}

@article{huang2026realistictritonbench,
  title={RealisticTritonBench: A Benchmark for Triton-Kernel Generation in Real-World AI Frameworks},
  author={Jinjun Huang and Zhongzhen Wen and Tongtong Xu and Meng Yan and Xin Xia and Zhongxin Liu},
  journal={arXiv preprint arXiv:2608.12004},
  year={2026},
  url={https://arxiv.org/abs/2608.12004}
}

@misc{nangia2026isobenchcodingagentsoptimize,
  title         = {{ISO-Bench}: Can Coding Agents Optimize Real-World Inference Workloads?},
  author        = {Ayush Nangia and Shikhar Mishra and Aman Gokrani and Paras Chopra},
  year          = {2026},
  eprint        = {2602.19594},
  archivePrefix = {arXiv},
  primaryClass  = {cs.LG},
  url           = {https://arxiv.org/abs/2602.19594}
}

@misc{williams2026sweserve,
  title         = {{SWE-Serve}: Benchmarking Agentic Engineering for Production Inference Serving},
  author        = {Jennifer Williams and Dave Farris and Jeff Farris and Jiantao Jiao},
  year          = {2026},
  eprint        = {2609.26777},
  archivePrefix = {arXiv},
  primaryClass  = {cs.AI},
  url           = {https://arxiv.org/abs/2609.26777}
}

@misc{ding2026phibench,
  title         = {{$\Phi$-Bench}: Can Large Language Models Engineer the Infrastructure That Powers Them?},
  author        = {Leilei Ding and Shumin Wang and Yuting Huang and Fanqi Wan and Yinmin Zhang and Qi Han and Yiming Xu and Feiyuan Zhang and Xiaomeng Chu and Guoliang You and Wuyang Zhang and Daxin Jiang and Yanyong Zhang},
  year          = {2026},
  eprint        = {2609.10226},
  archivePrefix = {arXiv},
  primaryClass  = {cs.CL},
  url           = {https://arxiv.org/abs/2609.10226}
}

@inproceedings{wang-etal-2026-livecannbench,
  title     = {{LiveCANNBench}: Benchmark {SWE} {AI} Coding for Ascend {CANN}},
  author    = {Sijie Wang and Kai Zhao and Wee Peng Tay and Shuo Zhang and Chengwen Liu and Quanjiang Guo and Junhao Ren and Xin Li and Heng Lian and Jingdi Lei and Rui She and Huacan Wang and Ronghao Chen},
  booktitle = {Findings of the Association for Computational Linguistics: ACL 2026},
  year      = {2026},
  month     = jul,
  address   = {San Diego, California, United States},
  publisher = {Association for Computational Linguistics},
  pages     = {22788--22803},
  doi       = {10.18653/v1/2026.findings-acl.1143},
  url       = {https://aclanthology.org/2026.findings-acl.1143/}
}

@misc{zan2025multiswebench,
  title         = {{Multi-SWE-bench}: A Multilingual Benchmark for Issue Resolving},
  author        = {Daoguang Zan and Zhirong Huang and Wei Liu and Hanwu Chen and Linhao Zhang and Shulin Xin and Lu Chen and Qi Liu and Xiaojian Zhong and Aoyan Li and Siyao Liu and Yongsheng Xiao and Liangqiang Chen and Yuyu Zhang and Jing Su and Tianyu Liu and Rui Long and Kai Shen and Liang Xiang},
  year          = {2025},
  eprint        = {2504.02605},
  archivePrefix = {arXiv},
  primaryClass  = {cs.SE},
  url           = {https://arxiv.org/abs/2504.02605}
}

@misc{openai2024swebenchverified,
  title        = {Introducing {SWE}-bench Verified},
  author       = {Neil Chowdhury and James Aung and Chan Jun Shern and Oliver Jaffe and Dane Sherburn and Giulio Starace and Evan Mays and Rachel Dias and Marwan Aljubeh and Mia Glaese and Carlos E. Jimenez and John Yang and Leyton Ho and Tejal Patwardhan and Kevin Liu and Aleksander Madry},
  year         = {2024},
  howpublished = {\url{https://openai.com/index/introducing-swe-bench-verified/}}
}

@inproceedings{yang2024sweagent,
  title     = {{SWE}-agent: Agent-Computer Interfaces Enable Automated Software Engineering},
  author    = {John Yang and Carlos E. Jimenez and Alexander Wettig and Kilian Lieret and Shunyu Yao and Karthik Narasimhan and Ofir Press},
  booktitle = {Advances in Neural Information Processing Systems},
  volume    = {37},
  pages     = {50528--50652},
  year      = {2024}
}

@inproceedings{wang2025openhands,
  title     = {{OpenHands}: An Open Platform for {AI} Software Developers as Generalist Agents},
  author    = {Xingyao Wang and Boxuan Li and Yufan Song and Frank F. Xu and Xiangru Tang and Mingchen Zhuge and Jiayi Pan and Yueqi Song and Bowen Li and Jaskirat Singh and Hoang H. Tran and Fuqiang Li and Ren Ma and Mingzhang Zheng and Bill Qian and Yanjun Shao and Niklas Muennighoff and Yizhe Zhang and Binyuan Hui and Junyang Lin and Robert Brennan and Hao Peng and Heng Ji and Graham Neubig},
  booktitle = {The Thirteenth International Conference on Learning Representations},
  pages     = {64910--64947},
  year      = {2025}
}

@inproceedings{zhang2024autocoderover,
  title     = {{AutoCodeRover}: Autonomous Program Improvement},
  author    = {Yuntong Zhang and Haifeng Ruan and Zhiyu Fan and Abhik Roychoudhury},
  booktitle = {Proceedings of the 33rd ACM SIGSOFT International Symposium on Software Testing and Analysis},
  pages     = {1592--1604},
  year      = {2024},
  publisher = {Association for Computing Machinery},
  doi       = {10.1145/3650212.3680384}
}

@article{xia2025agentless,
  title   = {Demystifying {LLM}-Based Software Engineering Agents},
  author  = {Chunqiu Steven Xia and Yinlin Deng and Soren Dunn and Lingming Zhang},
  journal = {Proceedings of the ACM on Software Engineering},
  volume  = {2},
  number  = {FSE},
  pages   = {801--824},
  year    = {2025},
  doi     = {10.1145/3715754}
}

@inproceedings{chen-etal-2025-locagent,
  title     = {{LocAgent}: Graph-Guided {LLM} Agents for Code Localization},
  author    = {Zhaoling Chen and Robert Tang and Gangda Deng and Fang Wu and Jialong Wu and Zhiwei Jiang and Viktor Prasanna and Arman Cohan and Xingyao Wang},
  booktitle = {Proceedings of the 63rd Annual Meeting of the Association for Computational Linguistics (Volume 1: Long Papers)},
  pages     = {8697--8727},
  year      = {2025},
  address   = {Vienna, Austria},
  publisher = {Association for Computational Linguistics},
  doi       = {10.18653/v1/2025.acl-long.426},
  url       = {https://aclanthology.org/2025.acl-long.426/}
}

@article{cassano2024knowledge,
  title   = {Knowledge Transfer from High-Resource to Low-Resource Programming Languages for Code {LLMs}},
  author  = {Federico Cassano and John Gouwar and Francesca Lucchetti and Claire Schlesinger and Anders Freeman and Carolyn Jane Anderson and Molly Q. Feldman and Michael Greenberg and Abhinav Jangda and Arjun Guha},
  journal = {Proceedings of the ACM on Programming Languages},
  volume  = {8},
  number  = {OOPSLA2},
  pages   = {677--708},
  year    = {2024},
  doi     = {10.1145/3689735}
}

@article{yeon2026inferencebench,
  title   = {InferenceBench: A Benchmark for Open-Ended LLM Inference Optimization by AI Agents},
  author  = {Yeon, Jehyeok and Rank, Ben and Andriushchenko, Maksym},
  journal = {arXiv preprint arXiv:2607.20468},
  year    = {2026}
}

@inproceedings{baronio2026kevin,
  title     = {{Kevin}: Multi-Turn {RL} for Generating {CUDA} Kernels},
  author    = {Baronio, Carlo and Marsella, Pietro and Pan, Ben and Alberti, Silas},
  booktitle = {The Fourteenth International Conference on Learning Representations (ICLR)},
  year      = {2026}
}

@inproceedings{dong2025qimengxpiler,
  title     = {{QiMeng-Xpiler}: Transcompiling Tensor Programs for Deep Learning Systems with a Neural-Symbolic Approach},
  author    = {Dong, Shouyang and Wen, Yuanbo and Bi, Jun and Huang, Di and Guo, Jiaming and Xu, Jianxing and Xu, Ruibai and Song, Xinkai and Hao, Yifan and Zhou, Xuehai and Chen, Yunji},
  booktitle = {Proceedings of the 19th USENIX Symposium on Operating Systems Design and Implementation (OSDI)},
  year      = {2025}
}

@article{joel2026lowresource,
  title     = {A Survey on {LLM}-Based Code Generation for Low-Resource and Domain-Specific Programming Languages},
  author    = {Joel, Sathvik and Wu, Jie JW and Fard, Fatemeh H.},
  journal   = {ACM Transactions on Software Engineering and Methodology (TOSEM)},
  year      = {2026}
}

@inproceedings{chai2025mceval,
  title     = {{McEval}: Massively Multilingual Code Evaluation},
  author    = {Chai, Linzheng and Liu, Shukai and Yang, Jian and Yin, Yuwei and Jin, Ke and Liu, Jiaheng and Sun, Tao and Zhang, Ge and Ren, Changyu and Guo, Hongcheng and Wang, Zekun and Wang, Boyang and Wu, Xianjie and Wang, Bing and Li, Tongliang and Yang, Liqun and Duan, Sufeng and Zhang, Zhaoxiang and Li, Zhoujun},
  booktitle = {The Thirteenth International Conference on Learning Representations (ICLR)},
  year      = {2025}
}

@inproceedings{wen2026multikernelbench,
  title     = {{MultiKernelBench}: A Multi-Platform Benchmark for Kernel Generation},
  author    = {Wen, Zhongzhen and Zhang, Yinghui and Li, Zhong and Liu, Zhongxin and Xie, Linna and Zhang, Tian},
  booktitle = {Proceedings of the 41st IEEE/ACM International Conference on Automated Software Engineering (ASE)},
  year      = {2026}
}

@inproceedings{he2026sweperf,
  title     = {{SWE-Perf}: Can Language Models Optimize Code Performance on Real-World Repositories?},
  author    = {He, Xinyi and Liu, Qian and Du, Mingzhe and Yan, Lin and Fan, Zhijie and Huang, Yiming and Yuan, Zejian and Ma, Zejun},
  booktitle = {Proceedings of the 43rd International Conference on Machine Learning (ICML)},
  year      = {2026}
}

@inproceedings{zhou2026featurebench,
  title     = {{FeatureBench}: Benchmarking Agentic Coding for Complex Feature Development},
  author    = {Zhou, Qixing and Zhang, Jiacheng and Wang, Haiyang and Hao, Rui and Wang, Jiahe and Han, Minghao and Yang, Yuxue and Wu, Shuzhe and Pan, Feiyang and Fan, Lue and Tu, Dandan and Zhang, Zhaoxiang},
  booktitle = {The Fourteenth International Conference on Learning Representations (ICLR)},
  year      = {2026}
}

@inproceedings{zhang2025swebenchlive,
  title     = {{SWE-bench} Goes Live!},
  author    = {Zhang, Linghao and He, Shilin and Zhang, Chaoyun and Kang, Yu and Li, Bowen and Xie, Chengxing and Wang, Junhao and Wang, Maoquan and Huang, Yufan and Fu, Shengyu and Nallipogu, Elsie and Lin, Qingwei and Dang, Yingnong and Rajmohan, Saravan and Zhang, Dongmei},
  booktitle = {Advances in Neural Information Processing Systems (NeurIPS) Datasets and Benchmarks Track},
  year      = {2025}
}

@inproceedings{badertdinov2025swerebench,
  title     = {{SWE-rebench}: An Automated Pipeline for Task Collection and Decontaminated Evaluation of Software Engineering Agents},
  author    = {Badertdinov, Ibragim and Golubev, Alexander and Nekrashevich, Maksim and Shevtsov, Anton and Karasik, Simon and Andriushchenko, Andrei and Trofimova, Maria and Litvintseva, Daria and Yangel, Boris},
  booktitle = {Advances in Neural Information Processing Systems (NeurIPS) Datasets and Benchmarks Track},
  year      = {2025}
}

@inproceedings{ouyang2025repograph,
  title     = {{RepoGraph}: Enhancing {AI} Software Engineering with Repository-Level Code Graph},
  author    = {Ouyang, Siru and Yu, Wenhao and Ma, Kaixin and Xiao, Zilin and Zhang, Zhihan and Jia, Mengzhao and Han, Jiawei and Zhang, Hongming and Yu, Dong},
  booktitle = {The Thirteenth International Conference on Learning Representations (ICLR)},
  year      = {2025}
}

@article{shi2026finding,
  title     = {From Finding to Fixing: How Useful is Fault Localization for Agentic Program Repair?},
  author    = {Shi, Xinyu and Yang, Zhou and Chen, An Ran},
  journal   = {arXiv preprint arXiv:2610.25826},
  year      = {2026}
}

@inproceedings{hu2025repo2run,
  title     = {{Repo2Run}: Automated Building Executable Environment for Code Repository at Scale},
  author    = {Hu, Ruida and Peng, Chao and Wang, Xinchen and Xu, Junjielong and Gao, Cuiyun},
  booktitle = {Advances in Neural Information Processing Systems (NeurIPS)},
  year      = {2025}
}

@article{bouzenia2025executionagent,
  title     = {You Name It, I Run It: An {LLM} Agent to Execute Tests of Arbitrary Projects},
  author    = {Bouzenia, Islem and Pradel, Michael},
  journal   = {Proceedings of the ACM on Software Engineering (ISSTA)},
  volume    = {2},
  number    = {ISSTA},
  year      = {2025}
}

@inproceedings{yang2025swesmith,
  title     = {{SWE-smith}: Scaling Data for Software Engineering Agents},
  author    = {Yang, John and Lieret, Kilian Adriano and Jimenez, Carlos E. and Wettig, Alexander and Khandpur, Kabir and Zhang, Yanzhe and Hui, Binyuan and Press, Ofir and Schmidt, Ludwig and Yang, Diyi},
  booktitle = {Advances in Neural Information Processing Systems (NeurIPS) Datasets and Benchmarks Track},
  year      = {2025}
}

@inproceedings{aleithan2026swebenchplus,
  title     = {{SWE-Bench+}: Enhanced Coding Benchmark for {LLMs}},
  author    = {Aleithan, Reem and Xue, Haoran and Mohajer, Mohammad Mahdi and Nnorom, Elijah and Uddin, Gias and Wang, Song},
  booktitle = {Proceedings of the ACM International Conference on AI-powered Software (AIware)},
  year      = {2026},
  doi       = {10.1145/3805760.3814924}
}

@inproceedings{majgaonkar2026behaviour,
  title     = {Understanding Code Agent Behaviour: An Empirical Study of Success and Failure Trajectories},
  author    = {Majgaonkar, Oorja and Fei, Zhiwei and Li, Xiang and Sarro, Federica and Ye, He},
  booktitle = {Proceedings of the 48th IEEE/ACM International Conference on Software Engineering (ICSE)},
  year      = {2026}
}

@inproceedings{alshahwan2024automated,
  author    = {Alshahwan, Nadia and Chheda, Jubin and Finegenova, Anastasia and Gokkaya, Beliz and Harman, Mark and Harper, Inna and Marginean, Alexandru and Sengupta, Shubho and Wang, Eddy},
  title     = {Automated Unit Test Improvement using Large Language Models at Meta},
  booktitle = {Proceedings of the 32nd ACM International Conference on the Foundations of Software Engineering (FSE)},
  year      = {2024},
  doi       = {10.1145/3640310.3674174}
}

@inproceedings{yu-etal-2025-utboost,
  author    = {Yu, Boxi and Zhu, Yuxuan and He, Pinjia and Kang, Daniel},
  title     = {{UTB}oost: Rigorous Evaluation of Coding Agents on {SWE}-Bench},
  booktitle = {Proceedings of the 63rd Annual Meeting of the Association for Computational Linguistics (Volume 1: Long Papers)},
  year      = {2025},
  pages     = {3762--3774},
  doi       = {10.18653/v1/2025.acl-long.189}
}

@inproceedings{lopes2021alive2,
  author    = {Lopes, Nuno P. and Lee, Juneyoung and Hur, Chung-Kil and Liu, Zhengyang and Regehr, John},
  title     = {Alive2: Bounded Translation Validation for {LLVM}},
  booktitle = {Proceedings of the 42nd ACM SIGPLAN International Conference on Programming Language Design and Implementation (PLDI)},
  year      = {2021},
  pages     = {65--79},
  doi       = {10.1145/3453483.3454030}
}

@misc{chen2026ascendinfrabench,
  title         = {{AscendInfraBench}: Benchmarking Coding Agents for Full-Lifecycle {LLM} Infrastructure Engineering on {Ascend} {NPUs}},
  author        = {Zechao Chen and Sijie Wang and Zheng Bian and Xiang Li and Runping Chen and Dabiao Huang and Zeyong Cai and Jianshe Zhang and Zhe Liu and Jiayu Pan and Yonghan Dong and Yaoyuan Wang},
  year          = {2026},
  eprint        = {2612.03065},
  archivePrefix = {arXiv},
  primaryClass  = {cs.AI},
  url           = {https://arxiv.org/abs/2612.03065}
}

\clearpage
\appendix
\renewcommand{\dbltopfraction}{0.88}
\renewcommand{\topfraction}{0.88}
\renewcommand{\textfraction}{0.08}
\renewcommand{\dblfloatpagefraction}{0.75}
\renewcommand{\floatpagefraction}{0.75}
\setcounter{dbltopnumber}{3}

\twocolumn[{%
\begin{apptoc}
\apptocsec{app_construction}{Benchmark Construction and Quality Control}
\apptocsub{app_pipeline_criteria}{Four-Stage Pipeline and Filtering Criteria}
\apptocsub{app_refinement}{Manual Refinement Protocol and Audit Examples}
\apptocsub{app_containers}{Containerized Execution Environment and Licensing}
\vspace{3pt}
\apptocsec{app_profiles}{Repository Profiles and Task Showcase}
\apptocsub{app_repo_stats}{Per-Repository Composition and Extended Statistics}
\apptocsub{app_showcase}{Representative Instances Across Stack Layers}
\vspace{3pt}
\apptocsec{app_setup}{Experimental Setup, Prompts, and Evaluation Details}
\apptocsub{app_agent_configs}{Agent Configurations, Budgets, and Resource Limits}
\apptocsub{app_prompts}{Prompt Templates for Raw and Oracle-Location Settings}
\apptocsub{app_metrics}{Localization Matching and Tool-Call Categorization}
\vspace{3pt}
\apptocsec{app_results}{Extended Quantitative Results and Failure Taxonomy}
\apptocsub{app_oracle_main}{Full Oracle-Location Results Across Configurations}
\apptocsub{app_breakdowns}{Breakdowns by Repository, Language, Device, Stack Layer, and Edit Scale}
\apptocsub{app_outcomes}{Execution Outcomes and Platform Failure Taxonomy}
\apptocsub{app_traj_time}{Module Localization, Trajectory Cost, and Quarterly Breakdown}
\vspace{3pt}
\apptocsec{app_case_study}{Qualitative Case Studies}
\apptocsub{app_case1}{Case 1: Cross-Layer Mislocalization (\texttt{AscendNPU-IR \#1042})}
\apptocsub{app_case2}{Case 2: On-Device NPU Semantics (\texttt{torchair \#3450})}
\apptocsub{app_case3}{Case 3: Dispersed Multi-Hunk Coordination (\texttt{vLLM-Ascend \#6602})}
\end{apptoc}
\vspace{8pt}
}]

\section{Benchmark Construction and Quality Control}
\label{app_construction}

\subsection{Four-Stage Pipeline and Filtering Criteria}
\label{app_pipeline_criteria}

\benchmark{} is assembled through the four-stage pipeline outlined in Section~\ref{sec_construction}. An initial collection pass over the \RepoNum{} Ascend repositories yielded \CandNum{} linked issue--pull-request candidates, which were reduced to 809 after static filtering, 172 after three-run execution validation, and 119 after manual audit. To ensure balanced ecosystem coverage with at least 10 verified tasks per repository across all four stack layers, we subsequently applied the identical four-stage verification and audit protocol to expand under-represented repositories by 38 additional tasks, producing the final \TaskNum{} verified instances. Table~\ref{tab_app_pipeline_criteria} summarizes the acceptance rules, rejection criteria, and reproducibility invariants enforced at each stage.

\begin{table*}[t]
\centering
\footnotesize
\setlength{\tabcolsep}{5pt}
\renewcommand{\arraystretch}{1.16}
\begin{tabular}{@{}p{2.6cm}p{5.8cm}p{6.4cm}@{}}
\toprule
\textbf{Stage} & \textbf{Acceptance and Construction Rule} & \textbf{Primary Rejection Criteria and Invariants} \\
\midrule
1. Collection & Link resolved issues to merged pull requests across \RepoNum{} Ascend repositories; extract base commit, gold patch, and test patch. & Discard pull requests without source-code edits, with empty test patches, or lacking an unambiguous base commit. \\
\midrule[0.3pt]
2. Static Filtering & Inspect issue descriptions, commit histories, and diffs for semantic consistency and self-containment. & Remove revert or sync PRs, underspecified or low-quality reports, issue--patch mismatches, and duplicate problems. \\
\midrule[0.3pt]
3. Execution Validation & Build a self-contained container image per candidate and execute fail-to-pass and pass-to-pass suites before and after the gold patch on real devices. & Discard candidates failing container builds, failing pre-patch regression checks, passing fail-to-pass tests before the patch, or showing non-determinism across three runs. \\
\midrule[0.3pt]
4. Manual Refinement & Audit problem statements, test assertions, and execution logs against the original issue and PR discussion; re-run three full validation passes after any edit. & Remove unfixable or ambiguous cases; clarify missing interface contracts and screenshot details without leaking gold code; decouple assertions from implementation details and add boundary checks. \\
\bottomrule
\end{tabular}
\caption{\textbf{Summary of the four-stage \benchmark{} construction pipeline.} Every retained instance passes three consistent end-to-end execution runs before and after applying the gold patch on real hardware.}
\label{tab_app_pipeline_criteria}
\end{table*}

\subsection{Manual Refinement Protocol and Audit Examples}
\label{app_refinement}

Following prior benchmark auditing protocols~\citep{openai2024swebenchverified,aleithan2026swebenchplus}, every candidate passing execution validation undergoes manual review against its original issue, pull-request thread, gold diff, and execution logs. Reviewers apply five standardized rules. First, non-English issue threads are translated into concise English while retaining exact code identifiers, compiler flags, and error logs. Second, technical specifications embedded solely in screenshots are transcribed into plain text so text-only coding agents have complete access to the specification. Third, when an evaluation test invokes a newly introduced public helper or API signature that is absent from the original report, reviewers add a minimal interface contract stating the expected callable name and observable behavior without revealing internal logic. Fourth, test assertions tightly coupled to gold implementation details such as exact internal variable names or log formatting are relaxed to verify observable behavior. Fifth, missing edge-case checks such as empty-tensor or negative-coordinate guards are supplemented and re-validated across three full runs on device.

Boxes~\ref{box_refine_ir574} and~\ref{box_refine_pt37880} illustrate two concrete before-and-after refinements drawn from our audit logs, demonstrating how ambiguous or screenshot-dependent issues are made self-contained while withholding the gold solution.

\begin{figure*}[t]
\begin{appbox}[label={box_refine_ir574}]{Manual Refinement --- Screenshot Transcription (\texttt{AscendNPU-IR \#574})}
\textbf{Before audit (raw issue excerpt, translated from Chinese):}\\
Code refactoring: replace \texttt{scf::for} op with \texttt{loopLikeOpInterface}. \textit{[Embedded screenshot image.png showing two API expressions.]} Review uses of \texttt{scf::for} op to check whether they can be replaced with \texttt{loopLikeOpInterface} so the interface supports both \texttt{scf::forOp} and \texttt{scf::whileOp}.\\[5pt]
\textbf{After audit (refined problem statement):}\\
Code refactoring: replace \texttt{scf::for} ops with \texttt{loopLikeOpInterface}. Replacement example from the screenshot: replace \texttt{scf::ForOp} with \texttt{LoopLikeOpInterface}; the two corresponding accesses are \texttt{loop.getTiedLoopInit(blockArg)} and \texttt{loopLikeOp.getYieldedValues()[index]}. Review uses of \texttt{scf::for} ops to determine whether they can be replaced with \texttt{loopLikeOpInterface}, so that the original interface can support both \texttt{scf::forOp} and \texttt{scf::whileOp}.\\[5pt]
\textbf{Audit rationale:} Transcribes the two MLIR accessor expressions that were otherwise invisible inside a raw PNG screenshot, without revealing which compiler passes or files require modification.
\end{appbox}
\end{figure*}

\begin{figure*}[t]
\begin{appbox}[label={box_refine_pt37880}]{Manual Refinement --- Interface Contract Clarification (\texttt{pytorch \#37880})}
\textbf{Before audit (raw issue excerpt, translated from Chinese):}\\
Fix DVM graph fusion codegen failure under dynamic shapes. Error: \texttt{TypeError: empty\_strided(): argument 'stride' (position 2) must be tuple of ints, but found element of type Mul at pos 0.} \textit{[Embedded traceback screenshot.]}\\[5pt]
\textbf{After audit (refined problem statement):}\\
Fix codegen failures in DVM graph fusion with dynamic shapes. DVM graph error in a dynamic-shape scenario: \texttt{TypeError: empty\_strided(): argument 'stride' (position 2) must be tuple of ints, but found element of type Mul at pos 0.} \textbf{Interface contract:} Provide \texttt{is\_fx\_dynamic(gm)} to determine whether an FX graph is dynamic, and make it callable from \texttt{graph\_fusion}. Skip \texttt{patch\_gm\_placeholder\_strides\_from\_codegen\_args} for dynamic cases; retain one call for static cases, passing the corresponding FX graph and codegen arguments.\\[5pt]
\textbf{Audit rationale:} Removes screenshot dependence and specifies the public helper name expected by the unit test suite while leaving graph traversal, dynamic-symbol detection, and file placement to the agent.
\end{appbox}
\end{figure*}

\subsection{Containerized Execution Environment and Licensing}
\label{app_containers}

To guarantee deterministic and isolated on-device evaluation~\citep{hu2025repo2run,bouzenia2025executionagent}, we package each of the \TaskNum{} instances into a dedicated self-contained Docker image pinned by SHA-256 digest. Each image pre-installs the matching CANN toolchain, Ascend userspace runtime driver (version 25.2.0), Python and C++ build dependencies, and a clean checkout of the target repository at its exact base commit under \texttt{/testbed}. Before publishing images for agent rollouts, an automated hygiene check verifies zero host directory mounts and confirms deletion of all residual gold patches, test patches, and validation artifacts from the container filesystem. During evaluation, each container is allocated 4 CPU cores, 16\,GB RAM, 16\,GB swap, a 512-PID limit, and the exact number of Ascend 910B NPUs required by the instance (0, 1, 2, or 4 NPUs from an 8-card host pool).

All \RepoNum{} upstream repositories are publicly hosted under permissive open-source licenses, namely Apache-2.0 (\texttt{AscendNPU-IR}, \texttt{RecSDK}, \texttt{vllm-ascend}), BSD-3-Clause (\texttt{DrivingSDK}, \texttt{pytorch}, \texttt{torchair}), and MulanPSL-2.0 (\texttt{MindIE-LLM}, \texttt{MindIE-SD}, \texttt{memfabric\_hybrid}). We strip personal tokens or private host references during auditing and will release the task metadata, container build recipes, evaluation harness, and execution logs under an open academic license compliant with all upstream terms.

\section{Repository Profiles and Task Showcase}
\label{app_profiles}

\subsection{Per-Repository Composition and Extended Statistics}
\label{app_repo_stats}

Table~\ref{tab_app_repo_profiles} details the composition of all \RepoNum{} repositories grouped by software stack layer, covering open-source license, maintenance category mix, language coupling, on-device NPU requirement, median patch scale, and issue date span. Every repository contributes at least 10 verified instances. Compiler and memory-fabric repositories (\texttt{AscendNPU-IR}, \texttt{RecSDK}, \texttt{memfabric\_hybrid}) are overwhelmingly C++, whereas serving and graph layers (\texttt{vllm-ascend}, \texttt{MindIE-SD}, \texttt{torchair}) are Python-heavy with critical C++/Python cross-boundary tasks in \texttt{pytorch}, \texttt{DrivingSDK}, and \texttt{vllm-ascend}.

\begin{table*}[t]
\centering
\scriptsize
\setlength{\tabcolsep}{4.2pt}
\renewcommand{\arraystretch}{1.15}
\begin{tabular}{@{}lllcccccc@{}}
\toprule
\textbf{Stack Layer} & \textbf{Repository} & \textbf{License} & \textbf{$n$} & \textbf{Bug/Feat/Perf} & \textbf{C++/Py/Mix} & \textbf{NPU} & \textbf{Med. F / H / L} & \textbf{Issue Span} \\
\midrule
Compiler/IR & \texttt{AscendNPU-IR} & Apache-2.0 & 46 & 15/25/6 & 46/0/0 & 3 & 2 / 5 / 118 & 2025-09 to 2026-07 \\
Serving & \texttt{vllm-ascend} & Apache-2.0 & 28 & 11/9/8 & 0/24/4 & 25 & 3.5 / 12.5 / 147 & 2025-07 to 2026-09 \\
Serving & \texttt{MindIE-SD} & MulanPSL-2.0 & 10 & 3/3/4 & 0/9/1 & 8 & 6 / 9.5 / 189 & 2025-12 to 2026-11 \\
Serving & \texttt{MindIE-LLM} & MulanPSL-2.0 & 10 & 7/3/0 & 0/8/2 & 0 & 2.5 / 5 / 44 & 2026-01 to 2026-07 \\
Framework/Graph & \texttt{pytorch} & BSD-3-Clause & 23 & 9/11/3 & 3/14/6 & 23 & 3 / 8 / 75 & 2026-05 to 2026-07 \\
Framework/Graph & \texttt{torchair} & BSD-3-Clause & 10 & 6/3/1 & 1/8/1 & 9 & 2.5 / 10.5 / 104 & 2023-12 to 2026-07 \\
Domain SDK & \texttt{DrivingSDK} & BSD-3-Clause & 10 & 5/5/0 & 1/3/6 & 8 & 4.5 / 9.5 / 221 & 2026-03 to 2026-11 \\
Domain SDK & \texttt{RecSDK} & Apache-2.0 & 10 & 2/8/0 & 9/1/0 & 9 & 4 / 8.5 / 118 & 2025-10 to 2026-05 \\
Domain SDK & \texttt{memfabric} & MulanPSL-2.0 & 10 & 8/1/1 & 9/0/1 & 1 & 2 / 5 / 29 & 2026-06 to 2026-11 \\
\midrule
\multicolumn{3}{@{}l}{\textbf{Total / Overall}} & \textbf{157} & \textbf{66/68/23} & \textbf{69/67/21} & \textbf{86} & \textbf{3 / 6 / 99} & 2023-12 to 2026-11 \\
\bottomrule
\end{tabular}
\caption{\textbf{Detailed profile of the \RepoNum{} repositories in \benchmark{}.} \textit{C++/Py/Mix} counts pure C++, pure Python, and mixed C++/Python gold patches; \textit{NPU} counts instances requiring at least one Ascend NPU during evaluation; \textit{Med.\ F / H / L} reports median edited implementation files, diff hunks, and changed lines.}
\label{tab_app_repo_profiles}
\end{table*}

Table~\ref{tab_app_extended_stats} expands Table~\ref{tab_statistics} from the main text by reporting standard deviations, quartiles, ranges, module and diff-hunk counts, and the separate distributions of fail-to-pass and pass-to-pass tests across all \TaskNum{} instances. Across mutually exclusive code-clue categories, 92 issues (58.6\%) name no code location, 12 (7.6\%) reference only files untouched by the gold patch, 39 (24.8\%) name only an edited symbol, 11 (7.0\%) name both an edited file and symbol, and 3 (1.9\%) name only an edited file. Across hardware allocation tiers, 71 instances run CPU-only (0 NPU), 80 require 1 NPU, 3 require 2 NPUs, and 3 require 4 NPUs.

\begin{table*}[t]
\centering
\footnotesize
\setlength{\tabcolsep}{5pt}
\renewcommand{\arraystretch}{1.14}
\begin{tabular}{@{}llrrrrrrr@{}}
\toprule
\multicolumn{2}{@{}l}{\textbf{Attribute}} & \textbf{Mean} & \textbf{Med.} & \textbf{Std} & \textbf{Min} & \textbf{$Q_{25}$} & \textbf{$Q_{75}$} & \textbf{Max} \\
\midrule
Issue & \# Words & 241 & 96 & 456 & 8 & 57 & 182 & 2{,}804 \\
\midrule[0.3pt]
\multirow{2}{*}{Codebase} & \# Source files & 1{,}361 & 1{,}304 & 685 & 171 & 969 & 1{,}737 & 3{,}312 \\
 & \# Lines (K) & 303 & 283 & 163 & 35 & 175 & 448 & 744 \\
\midrule[0.3pt]
\multirow{5}{*}{Gold patch} & \# Lines & 341 & 99 & 943 & 1 & 41 & 262 & 9{,}860 \\
 & \# Files & 4.4 & 3 & 5.2 & 1 & 1 & 5 & 39 \\
 & \# Modules & 5.8 & 4 & 8.0 & 1 & 2 & 7 & 67 \\
 & \# Functions & 14.0 & 7 & 24.9 & 0 & 3 & 15 & 176 \\
 & \# Diff hunks & 11.5 & 6 & 13.4 & 1 & 3 & 14 & 69 \\
\midrule[0.3pt]
\multirow{3}{*}{Tests} & \# Fail-to-pass & 2.0 & 1 & 1.9 & 1 & 1 & 2 & 15 \\
 & \# Pass-to-pass & 6.6 & 1 & 26.8 & 1 & 1 & 1 & 193 \\
 & \# Total cases & 8.5 & 2 & 27.1 & 2 & 2 & 4 & 194 \\
\bottomrule
\end{tabular}
\caption{\textbf{Extended statistics of \benchmark{} across all \TaskNum{} instances.} Codebase metrics count source files at the base commit; gold patch metrics cover implementation files.}
\label{tab_app_extended_stats}
\end{table*}

\subsection{Representative Instances Across Stack Layers}
\label{app_showcase}

While Figure~\ref{fig_case} in the main text illustrates a serving-layer Python bug in \texttt{vllm-ascend}, Boxes~\ref{box_case_ir587}, \ref{box_case_drv2475}, and~\ref{box_case_mem1692} showcase three additional instances spanning the compiler, AscendC kernel, and distributed memory-fabric layers across C++ performance optimizations and on-device bug fixes.

\begin{figure*}[t]
\begin{appbox}[label={box_case_ir587}]{Task Showcase --- Compiler/IR C++ Performance Optimization (\texttt{AscendNPU-IR \#587})}
\textbf{Metadata:} Pure C++ \textbar{} CPU-only MLIR/LIT \textbar{} 3 impl.\ files, 208 diff lines \textbar{} 1 MLIR test file.\\[4pt]
\textbf{Problem statement (abridged):} \texttt{int32} compare ops degrade to scalar instructions with poor performance. Emulate them using vector instructions to improve performance via two paths. (1) When the user provides \texttt{extension.compile\_hint(c, "enable\_high\_performance\_compare")} guaranteeing identical sign bits, lower \texttt{a > b} to \texttt{(a - b).tofloat() > 0}. (2) Otherwise, lower to a sign-safe general vector sequence combining \texttt{(a - b).tofloat() > 0} with sign-bit checks \texttt{(a >{}> 31) == 0} and \texttt{(b >{}> 31) == 0}.\\[4pt]
\textbf{Gold fix summary:} Adds \texttt{createVorOp} and \texttt{createVnotOp} helpers in \texttt{HFusion/Utils/Utils.\{h,cpp\}} and implements \texttt{buildSubAndCompareCond} inside \texttt{HFusion/Transforms/Normalize.cpp} to rewrite \texttt{int32} comparison patterns under both hinted and unhinted lowering modes.
\end{appbox}
\end{figure*}

\begin{figure*}[t]
\begin{appbox}[label={box_case_drv2475}]{Task Showcase --- Domain SDK On-Device AscendC Kernel Bug (\texttt{DrivingSDK \#2475})}
\textbf{Metadata:} Pure C++ (AscendC kernel) \textbar{} On-device NPU \textbar{} 1 impl.\ file, 17 diff lines \textbar{} PyTorch NPU test.\\[4pt]
\textbf{Problem statement (abridged):} \texttt{border\_align} produces incorrect output for negative input coordinates on Ascend hardware.\\[4pt]
\textbf{Gold fix summary:} Clamps \texttt{yLoc} and \texttt{xLoc} to \texttt{0.0f} whenever \texttt{<= 0.0f} before casting to \texttt{xFloor}/\texttt{yFloor} inside \texttt{kernels/border\_align/op\_kernel/border\_align.cpp}, preventing out-of-bounds feature indexing during bilinear sampling on device.
\end{appbox}
\begin{appbox}[label={box_case_mem1692}]{Task Showcase --- Domain SDK C++ Distributed Transport Optimization (\texttt{memfabric \#1692})}
\textbf{Metadata:} Pure C++ \textbar{} CPU/UT \textbar{} 3 impl.\ files, 180 diff lines \textbar{} C++ unit test suite.\\[4pt]
\textbf{Problem statement (abridged):} Large Device URMA transfers incur descriptor construction and flattening overhead, and continuous queuing within kernel batch mode can be optimized. (1) Submit at most 128 descriptors per kernel batch and execute \texttt{BatchModeEnd}/\texttt{Start} between batches while retaining tag, fence, marker, drain, and notify logic. (2) Reuse descriptor arrays for located ranks, reserve capacity, remove empty groups, and move the array directly when flattening a single rank.\\[4pt]
\textbf{Gold fix summary:} Refactors \texttt{DeviceUrmaTransportManager} in \texttt{device\_urma\_transport\_manager.\{h,cpp\}} to pre-reserve per-rank descriptor vectors and single-rank move semantics, and updates \texttt{hybm\_batch\_transfer.cc} to flush kernel batches at the 128-descriptor boundary.
\end{appbox}
\end{figure*}

\section{Experimental Setup, Prompts, and Evaluation Details}
\label{app_setup}

\subsection{Agent Configurations, Budgets, and Resource Limits}
\label{app_agent_configs}

We evaluate eight combinations spanning three autonomous coding-agent harnesses, namely \emph{Codex}, \emph{DeepSeekHarness} (DSH), and \emph{Claude Code}, paired with four frontier backbone models, namely \emph{DeepSeek-V4.1-Flash}, \emph{Qwen3.8-Max}, \emph{GPT-6.1-sol}, and \emph{GPT-6-astra}~\citep{yang2024sweagent,wang2025openhands}. Table~\ref{tab_app_agent_configs} records the exact API protocol, reasoning effort, temperature, context window, and output token cap used for every configuration. Every rollout enforces a unified trajectory limit of 1{,}000{,}000 effective tokens, a 330\,s per-request API timeout, a 900\,s workspace preparation timeout, and a 180\,s patch finalization timeout inside isolated containers with 4 CPU cores, 16\,GB RAM, and 512 PIDs. During on-device evaluation, generated patches are applied to fresh containers and verified against the hidden fail-to-pass and pass-to-pass test suites on Ascend 910B devices.

\begin{table*}[t]
\centering
\scriptsize
\setlength{\tabcolsep}{4.8pt}
\renewcommand{\arraystretch}{1.14}
\begin{tabular}{@{}llcccccc@{}}
\toprule
\textbf{Model} & \textbf{Harness} & \textbf{API Protocol} & \textbf{Effort} & \textbf{Temp.} & \textbf{Context Cap} & \textbf{Max Output} & \textbf{Token Budget} \\
\midrule
DeepSeek-V4.1-Flash\modelicon{deepseek} & Claude Code & Messages  & max   & default & 1{,}048{,}576 & 393{,}216 & 1{,}000{,}000 \\
DeepSeek-V4.1-Flash\modelicon{deepseek} & DSH         & Responses & max   & default & 1{,}048{,}576 & 393{,}216 & 1{,}000{,}000 \\
GPT-6-astra\modelicon{openai}           & Codex       & Responses & max   & default & 1{,}050{,}000 & 128{,}000 & 1{,}000{,}000 \\
DeepSeek-V4.1-Flash\modelicon{deepseek} & Codex       & Responses & max   & default & 1{,}048{,}576 & 393{,}216 & 1{,}000{,}000 \\
Qwen3.8-Max\modelicon{qwen}             & Codex       & Responses & xhigh & 0       & 1{,}000{,}000 & 131{,}072 & 1{,}000{,}000 \\
GPT-6.1-sol\modelicon{openai}           & Codex       & Responses & max   & default & 1{,}050{,}000 & 128{,}000 & 1{,}000{,}000 \\
Qwen3.8-Max\modelicon{qwen}             & DSH         & Responses & xhigh & 0       & 1{,}000{,}000 & 131{,}072 & 1{,}000{,}000 \\
Qwen3.8-Max\modelicon{qwen}             & Claude Code & Messages  & xhigh & 0       & 1{,}000{,}000 & 131{,}072 & 1{,}000{,}000 \\
\bottomrule
\end{tabular}
\caption{\textbf{Exact configuration matrix of the eight evaluated agent setups.} ``default'' denotes model-managed reasoning decoding where explicit temperature overrides are unsupported or left at provider defaults.}
\label{tab_app_agent_configs}
\end{table*}

\subsection{Prompt Templates for Raw and Oracle-Location Settings}
\label{app_prompts}

Boxes~\ref{box_prompt_raw} and~\ref{box_prompt_oracle} present the verbatim prompt structures supplied to every harness under the \emph{Raw} and \emph{Oracle location} settings. Under \emph{Oracle location}, the prompt appends only an \texttt{<implementation\_locations>} block enumerating the relative file paths and symbol names touched by the gold patch, together with a brief flag when an edited file introduces new definitions absent from the base commit. No diff lines, test files, or algorithmic hints are disclosed.

\begin{figure*}[t]
\begin{appbox}[label={box_prompt_raw}]{Verbatim Prompt Template --- Raw Setting}
\ttfamily\small
<problem\_statement>\\[5pt]
Current working directory: \textasciigrave/testbed\textasciigrave. Please directly modify the source code in the current working tree to solve the problem above.
\end{appbox}
\begin{appbox}[label={box_prompt_oracle}]{Verbatim Prompt Template --- Oracle-Location Setting (Excerpt from \texttt{AscendNPU-IR \#1085})}
\ttfamily\small
<problem\_statement>\\[5pt]
Implementation locations are listed below.\\[4pt]
<implementation\_locations>\\
- bishengir/include/bishengir/Dialect/HIVM/Transforms/InferHIVMMemScope.h\\
\hspace*{1.5em}- mlir::hivm\\
- bishengir/lib/Dialect/HIVM/Transforms/BufferizableOpInterfaceImpl.cpp\\
\hspace*{1.5em}- mlir::hivm::registerBufferizableOpInterfaceExternalModels\\
\hspace*{1.5em}- Includes new definitions that are not present in the base repository.\\
- bishengir/lib/Dialect/HIVM/Transforms/CloneTensorEmpty.cpp\\
\hspace*{1.5em}- populateCloneTensorEmptyPattern\\
\textit{[... remaining gold implementation files and symbol names ...]}\\
</implementation\_locations>\\[5pt]
Current working directory: \textasciigrave/testbed\textasciigrave. Please directly modify the source code in the current working tree to solve the problem above.
\end{appbox}
\end{figure*}

\subsection{Localization Matching and Tool-Call Categorization}
\label{app_metrics}

\paragraph{Implementation file filter and symbol extraction.}
To evaluate fault localization cleanly without rewarding edits to test suites or documentation, we restrict both gold and generated patches to implementation source files matching C/C++/CUDA/TableGen extensions (\texttt{.cpp}, \texttt{.cc}, \texttt{.cxx}, \texttt{.c}, \texttt{.h}, \texttt{.hpp}, \texttt{.hh}, \texttt{.hxx}, \texttt{.cu}, \texttt{.cuh}, \texttt{.td}, \texttt{.inc}), Python (\texttt{.py}), and MLIR (\texttt{.mlir}). We exclude git submodule pointers, files appearing in the hidden test patch, test/documentation/CI directories (\texttt{test}, \texttt{tests}, \texttt{ut}, \texttt{st}, \texttt{docs}, \texttt{.github}, \texttt{ci}), test filenames (\texttt{test\_*}, \texttt{*\_test.*}), and build/configuration scripts (\texttt{CMakeLists.txt}, \texttt{*.cmake}, \texttt{*.sh}, \texttt{*.yaml}, \texttt{*.md}). An explicit path whitelist retains \texttt{examples/atb\_models/atb\_llm/}, where core \texttt{MindIE-LLM} source code resides.

For each edited implementation file, we extract edited entities at three granularities against the repository at its base commit (and against the post-patch buffer for newly created definitions): (1) \emph{file} paths, (2) \emph{modules} (top-level classes, namespaces, or file-level module scopes), and (3) \emph{functions} (Python \texttt{def}/\texttt{async def} nodes via Python's \texttt{ast} parser and C++ function/method definitions via a comment- and string-stripped brace-balanced parser; TableGen \texttt{.td} records are parsed at the module level, yielding 156 function-eligible instances out of \TaskNum{} because \texttt{AscendNPU-IR \#1211} modifies only \texttt{.td} definitions). Given predicted entity set $P$ and non-empty gold entity set $G$ at granularity $g$, we compute per-instance precision $|P \cap G| / |P|$ (0 if $P = \emptyset$), recall $|P \cap G| / |G|$, and the binary \emph{localized} indicator $\mathbb{I}[G \subseteq P]$, averaging macro-wise across eligible instances.

\paragraph{Tool-call categorization.}
To compare agent interaction behavior uniformly across Codex, DSH, and Claude Code, every native tool invocation and compound shell command is unwrapped (splitting chained segments on \texttt{\&\&}, \texttt{||}, \texttt{;}, and pipes, and inspecting inline \texttt{python -c} or heredoc scripts) and assigned to one of four functional categories using the strict priority order $\text{Build/Test} > \text{Edit} > \text{Search/Grep} > \text{Read}$ when a single shell call combines multiple actions. Table~\ref{tab_app_tool_taxonomy} lists the exact mapping rules; every one of the 1{,}256 raw trajectories yields non-zero categorized tool calls.

\begin{table}[t]
\centering
\scriptsize
\setlength{\tabcolsep}{4pt}
\renewcommand{\arraystretch}{1.14}
\begin{tabular}{@{}p{1.95cm}p{5.25cm}@{}}
\toprule
\textbf{Category} & \textbf{Representative Native Tools and Shell Commands} \\
\midrule
Build/Test\newline(prio.\ 4) & \texttt{pytest}, \texttt{llvm-lit}, \texttt{ctest}, \texttt{cmake}, \texttt{ninja}, \texttt{make}, \texttt{g++}, \texttt{clang++}, \texttt{bishengir-opt}, \texttt{bishengir-compile}, \texttt{msopgen}, \texttt{ccec}, \texttt{pip install}, \texttt{python -m pytest/unittest}, build/test scripts. \\
\midrule[0.3pt]
Edit\newline(prio.\ 3) & Native edit/write tools, \texttt{apply\_patch}, \texttt{patch}, \texttt{sed -i}, \texttt{tee}, file redirections (\texttt{>}, \texttt{>{}>}), \texttt{mv}, \texttt{cp}, \texttt{rm}, \texttt{git apply/checkout/restore/reset}. \\
\midrule[0.3pt]
Search/Grep\newline(prio.\ 2) & Native grep/glob/search tools, \texttt{rg}, \texttt{grep}, \texttt{find}, \texttt{fd}, \texttt{ls}, \texttt{tree}, \texttt{which}, \texttt{git grep/log/status/diff/show/ls-files/blame}. \\
\midrule[0.3pt]
Read\newline(prio.\ 1) & Native file-read tools, \texttt{cat}, \texttt{nl}, \texttt{head}, \texttt{tail}, \texttt{sed} (non-in-place), \texttt{wc}, \texttt{stat}, \texttt{awk}, \texttt{cut}, \texttt{xxd}. \\
\bottomrule
\end{tabular}
\caption{\textbf{Four-category tool-call taxonomy} applied uniformly across all three coding-agent harnesses. Compound shell calls take the highest-priority category present.}
\label{tab_app_tool_taxonomy}
\end{table}

\section{Extended Quantitative Results and Failure Taxonomy}
\label{app_results}

\subsection{Full Oracle-Location Results Across Configurations}
\label{app_oracle_main}

Table~\ref{tab_app_oracle_main} mirrors Table~\ref{tab_rq1_main} under the \emph{Oracle location} setting across all \TaskNum{} instances and eight configurations. Supplying gold implementation files and symbols raises mean file recall from 69.6\% to 94.4\% and function recall from 46.6\% to 68.2\%, lifting every configuration by 2.5 to 15.3 pp and raising the pooled mean from 29.0\% to 37.8\% (+8.8 pp). DSH with Qwen3.8-Max achieves the strongest oracle resolution at 42.0\% (+15.3 pp), followed closely by Codex with GPT-6.1-sol at 41.4\% (+13.4 pp) and DSH with DeepSeek-V4.1-Flash at 40.8\% (+9.6 pp). Across task types, oracle locations lift bug fixes from 31.2\% to 40.3\%, feature requests from 28.9\% to 38.2\%, and performance optimizations from 22.8\% to 29.3\%, while mean token usage shifts only slightly from 257K to 253K. Despite near-ceiling file localization, 62.2\% of oracle trajectories still fail on-device verification.

\begin{table*}[t]
\centering
\footnotesize
\setlength{\tabcolsep}{2.9pt}
\renewcommand{\arraystretch}{1.14}
\begin{tabular}{@{}llccccc>{\columncolor{white}}p{0pt}cccc>{\columncolor{white}}p{0pt}c}
\toprule
 & & \multicolumn{5}{c}{Resolved (\%)} & & \multicolumn{4}{c}{Localization (\%)} & & Cost \\
\cmidrule(lr){3-7}\cmidrule(lr){9-12}\cmidrule(lr){14-14}
 & & & & & & & & \multicolumn{2}{c}{File} & \multicolumn{2}{c}{Func.} & & \\
\cmidrule(lr){9-10}\cmidrule(lr){11-12}
Model & Agent & Overall & Bug & Perf. & Feat. & Patch & & Prec. & Rec. & Prec. & Rec. & & Tokens \\
\midrule
DeepSeek-V4.1-Flash\modelicon{deepseek} & Claude Code & \cellcolor{ovBlue!26}38.9\oragain{+4.5} & \cellcolor{ovBlue!26}42.4 & \cellcolor{ovBlue!14}26.1 & \cellcolor{ovBlue!21}39.7 & \cellcolor{ovBlue!34}\textbf{100.0} &  & \cellcolor{ovBlue!20}91.6 & \cellcolor{ovBlue!10}92.5 & \cellcolor{ovBlue!18}61.8 & \cellcolor{ovBlue!20}68.7 &  & \cellcolor{ovBlue!4}335K \\
DeepSeek-V4.1-Flash\modelicon{deepseek} & DSH & \cellcolor{ovBlue!31}40.8\oragain{+9.6} & \cellcolor{ovBlue!20}39.4 & \cellcolor{ovBlue!19}30.4 & \cellcolor{ovBlue!30}\underline{45.6} & \cellcolor{ovBlue!34}\textbf{100.0} &  & \cellcolor{ovBlue!20}91.4 & \cellcolor{ovBlue!16}93.9 & \cellcolor{ovBlue!16}60.5 & \cellcolor{ovBlue!18}68.2 &  & \cellcolor{ovBlue!7}321K \\
GPT-6-astra\modelicon{openai} & Codex & \cellcolor{ovBlue!16}35.0\oragain{+5.7} & \cellcolor{ovBlue!31}\underline{45.5} & \cellcolor{ovBlue!14}26.1 & \cellcolor{ovBlue!4}27.9 & \cellcolor{ovBlue!29}\underline{99.4} &  & \cellcolor{ovBlue!28}93.7 & \cellcolor{ovBlue!23}95.4 & \cellcolor{ovBlue!33}\underline{70.2} & \cellcolor{ovBlue!15}67.4 &  & \cellcolor{ovBlue!34}\textbf{187K} \\
DeepSeek-V4.1-Flash\modelicon{deepseek} & Codex & \cellcolor{ovBlue!4}30.6\oragain{+2.5} & \cellcolor{ovBlue!4}30.3 & \cellcolor{ovBlue!14}26.1 & \cellcolor{ovBlue!10}32.4 & \cellcolor{ovBlue!24}98.7 &  & \cellcolor{ovBlue!29}\underline{94.0} & \cellcolor{ovBlue!10}92.6 & \cellcolor{ovBlue!22}64.1 & \cellcolor{ovBlue!4}65.0 &  & \cellcolor{ovBlue!15}279K \\
Qwen3.8-Max\modelicon{qwen} & Codex & \cellcolor{ovBlue!26}38.9\oragain{+10.8} & \cellcolor{ovBlue!23}40.9 & \cellcolor{ovBlue!24}\underline{34.8} & \cellcolor{ovBlue!19}38.2 & \cellcolor{ovBlue!34}\textbf{100.0} &  & \cellcolor{ovBlue!34}\textbf{95.4} & \cellcolor{ovBlue!21}94.9 & \cellcolor{ovBlue!20}62.8 & \cellcolor{ovBlue!21}\underline{69.0} &  & \cellcolor{ovBlue!29}210K \\
GPT-6.1-sol\modelicon{openai} & Codex & \cellcolor{ovBlue!32}\underline{41.4}\oragain{+13.4} & \cellcolor{ovBlue!34}\textbf{47.0} & \cellcolor{ovBlue!34}\textbf{43.5} & \cellcolor{ovBlue!15}35.3 & \cellcolor{ovBlue!34}\textbf{100.0} &  & \cellcolor{ovBlue!34}\textbf{95.4} & \cellcolor{ovBlue!29}\underline{96.7} & \cellcolor{ovBlue!34}\textbf{71.1} & \cellcolor{ovBlue!21}\underline{69.0} &  & \cellcolor{ovBlue!30}\underline{206K} \\
Qwen3.8-Max\modelicon{qwen} & DSH & \cellcolor{ovBlue!34}\textbf{42.0}\oragain{+15.3} & \cellcolor{ovBlue!29}43.9 & \cellcolor{ovBlue!4}17.4 & \cellcolor{ovBlue!34}\textbf{48.5} & \cellcolor{ovBlue!34}\textbf{100.0} &  & \cellcolor{ovBlue!28}93.9 & \cellcolor{ovBlue!34}\textbf{97.8} & \cellcolor{ovBlue!24}65.2 & \cellcolor{ovBlue!34}\textbf{71.9} &  & \cellcolor{ovBlue!18}267K \\
Qwen3.8-Max\modelicon{qwen} & Claude Code & \cellcolor{ovBlue!16}35.0\oragain{+8.9} & \cellcolor{ovBlue!9}33.3 & \cellcolor{ovBlue!19}30.4 & \cellcolor{ovBlue!19}38.2 & \cellcolor{ovBlue!4}96.2 &  & \cellcolor{ovBlue!4}87.1 & \cellcolor{ovBlue!4}91.3 & \cellcolor{ovBlue!4}53.6 & \cellcolor{ovBlue!11}66.5 &  & \cellcolor{ovBlue!28}217K \\
\midrule
\multicolumn{2}{@{}l}{Mean} & 37.8\oragain{+8.8} & 40.3 & 29.3 & 38.2 & 99.3 & & 92.8 & 94.4 & 63.7 & 68.2 & & 253K \\
\bottomrule
\end{tabular}
\caption{\textbf{Full main results on \benchmark{} under the oracle-location setting.} Mirroring Table~\ref{tab_rq1_main}, we report single-run resolved rates (with green pp gains over raw evaluation), non-empty patch rates, localization precision and recall, and mean effective tokens across \TaskNum{} instances. Best and second-best values per column are \textbf{bold} and \underline{underlined}.}
\label{tab_app_oracle_main}
\end{table*}

\subsection{Breakdowns by Repository, Language, Device, Stack Layer, and Edit Scale}
\label{app_breakdowns}

\begin{figure*}[t]
\centering
\includegraphics[width=\textwidth]{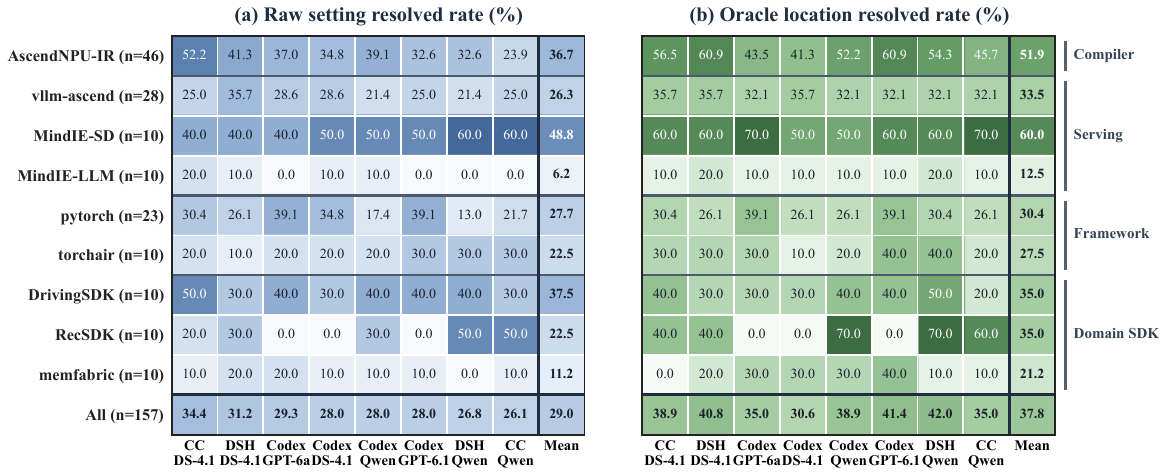}
\caption{\textbf{Per-repository resolved rates across all eight configurations.} (a) Raw setting and (b) oracle-location setting across all \RepoNum{} repositories grouped by stack layer, together with row and column means over all \TaskNum{} instances.}
\label{fig_app_repo_heatmap}
\end{figure*}

Figure~\ref{fig_app_repo_heatmap} visualizes the complete $9 \times 8$ repository-by-configuration resolution matrix under both Raw and Oracle-location settings, and Table~\ref{tab_app_repo_perf} pairs per-repository resolution with localization accuracy and raw/oracle build-error rates. Two striking repository-level patterns emerge. First, \texttt{memfabric\_hybrid} achieves the highest file localization (80.0\%) and function recall (72.9\%) in the entire benchmark yet resolves only 11.2\% raw because 68.8\% of raw patches fail C++/CMake compilation; \texttt{RecSDK} exhibits a similar 40.0\% build-error rate. Second, within the serving layer, \texttt{MindIE-SD} resolves 48.8\% raw and 60.0\% under oracle with only 3.8\% build errors, whereas \texttt{MindIE-LLM} resolves just 6.2\% raw and 12.5\% under oracle alongside the lowest file localization (32.5\%).

\begin{table*}[t]
\centering
\scriptsize
\setlength{\tabcolsep}{4.2pt}
\renewcommand{\arraystretch}{1.14}
\begin{tabular}{@{}llcccccccc@{}}
\toprule
\textbf{Stack Layer} & \textbf{Repository} & \textbf{$n$} & \textbf{File Loc.} & \textbf{Func.\ Rec.} & \textbf{Raw (\%)} & \textbf{Oracle (\%)} & \textbf{Bld.\ Err.\ Raw} & \textbf{Bld.\ Err.\ Ora.} & \textbf{Crash Raw} \\
\midrule
Compiler/IR & \texttt{AscendNPU-IR} & 46 & 54.6 & 41.8 & 36.7 & 51.9\oragain{+15.2} & 7.9 & 6.5 & 0.5 \\
Serving & \texttt{vllm-ascend} & 28 & 54.0 & 48.3 & 26.3 & 33.5\oragain{+7.1} & 13.4 & 14.3 & 5.4 \\
Serving & \texttt{MindIE-SD} & 10 & 60.0 & 55.3 & 48.8 & 60.0\oragain{+11.2} & 3.8 & 6.2 & 1.2 \\
Serving & \texttt{MindIE-LLM} & 10 & 32.5 & 33.5 & 6.2 & 12.5\oragain{+6.2} & 12.5 & 15.0 & 0.0 \\
Framework/Graph & \texttt{pytorch} & 23 & 44.6 & 43.2 & 27.7 & 30.4\oragain{+2.7} & 21.7 & 27.7 & 4.3 \\
Framework/Graph & \texttt{torchair} & 10 & 36.2 & 37.3 & 22.5 & 27.5\oragain{+5.0} & 10.0 & 12.5 & 3.8 \\
Domain SDK & \texttt{DrivingSDK} & 10 & 58.8 & 37.4 & 37.5 & 35.0\oradrop{-2.5} & 25.0 & 27.5 & 0.0 \\
Domain SDK & \texttt{RecSDK} & 10 & 53.8 & 67.2 & 22.5 & 35.0\oragain{+12.5} & 40.0 & 23.8 & 3.8 \\
Domain SDK & \texttt{memfabric} & 10 & 80.0 & 72.9 & 11.2 & 21.2\oragain{+10.0} & 68.8 & 68.8 & 5.0 \\
\midrule
\multicolumn{2}{@{}l}{\textbf{All repositories}} & \textbf{157} & \textbf{52.6} & \textbf{46.6} & \textbf{29.0} & \textbf{37.8}\oragain{+8.8} & \textbf{18.1} & \textbf{18.3} & \textbf{2.6} \\
\bottomrule
\end{tabular}
\caption{\textbf{Per-repository performance, localization, and platform-error rates} pooled across all eight configurations (1{,}256 raw and 1{,}256 oracle runs). Oracle percentages show pp gains or drops relative to raw evaluation.}
\label{tab_app_repo_perf}
\end{table*}

\begin{figure}[t]
\centering
\includegraphics[width=\columnwidth]{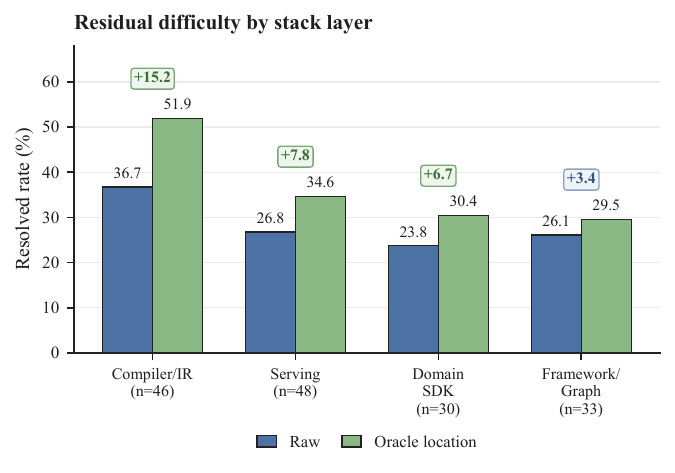}
\caption{\textbf{Residual difficulty by software stack layer.} Pooled raw versus oracle resolved rates across all four stack layers over 1{,}256 paired runs.}
\label{fig_app_layer_oracle}
\end{figure}

\begin{figure*}[t]
\centering
\includegraphics[width=\textwidth]{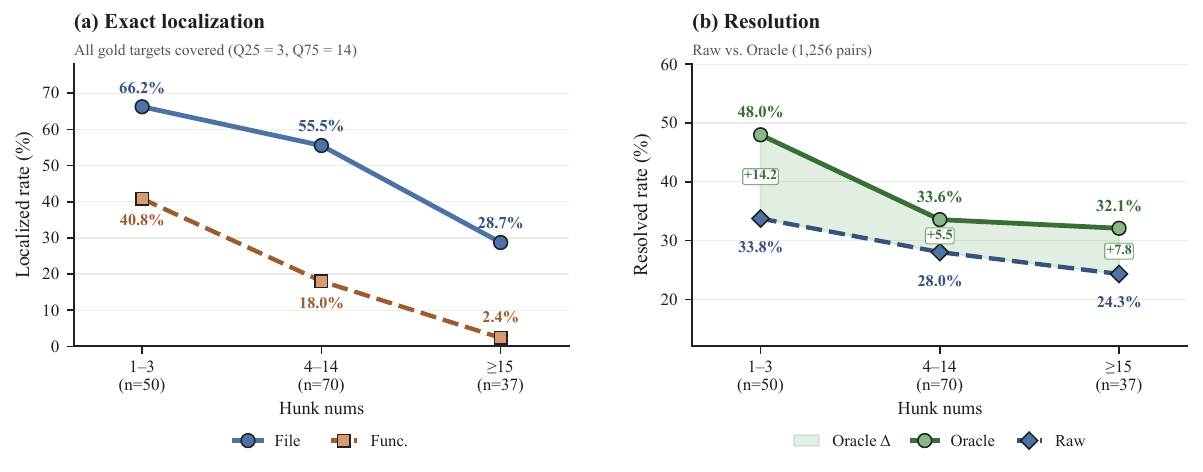}
\caption{\textbf{Impact of edit dispersion across gold diff-hunk quartiles ($Q_{25}=3$, $Q_{75}=14$).} (a) Exact file and function localization rates drop sharply as edits disperse across hunks. (b) Both raw and oracle resolved rates decline monotonically across hunk tiers.}
\label{fig_app_edited_hunks}
\end{figure*}

Figures~\ref{fig_app_layer_oracle} and~\ref{fig_app_edited_hunks} supplement Table~\ref{tab_rq4_breakdown} visually. Figure~\ref{fig_app_layer_oracle} highlights the strong asymmetry in residual difficulty across stack layers, where oracle locations unlock a 15.2 pp surge on Compiler/IR (36.7\% to 51.9\%) compared with modest shifts on Serving (7.8 pp), Domain SDK (6.7 pp), and Framework/Graph (3.4 pp). Figure~\ref{fig_app_edited_hunks} illustrates the steep monotonic collapse across diff-hunk quartiles ($Q_{25}=3$, $Q_{75}=14$), where exact function localization drops from 40.8\% on compact 1--3 hunk patches to just 2.4\% on dispersed patches with at least 15 hunks.

Table~\ref{tab_app_dev_lang} further disentangles hardware execution from language coupling and multi-NPU scaling. Controlling for language, on-device NPU execution severely depresses oracle gains on Pure-C++ tasks (11.7 pp vs.\ 14.2 pp CPU-only) while nearly doubling raw build errors (36.7\% vs.\ 19.8\%). Most notably, across the 18 mixed C++/Python NPU tasks, supplying oracle edit locations yields a slight net decrease of 1.4 pp (22.2\% to 20.8\%) while runtime crashes or hangs reach 10.4\%. Partitioning by required NPU count shows an even steeper cliff on multi-card distributed tasks, where 4-NPU instances resolve at only 4.2\% raw and 0.0\% under oracle with 25.0\% crashes or hangs and 20.8\% build errors.

\begin{table*}[t]
\centering
\scriptsize
\setlength{\tabcolsep}{5pt}
\renewcommand{\arraystretch}{1.14}
\begin{tabular}{@{}llccccccc@{}}
\toprule
\textbf{Device Execution} & \textbf{Language / Tier} & \textbf{$n$} & \textbf{File Loc.} & \textbf{Func.\ Rec.} & \textbf{Raw (\%)} & \textbf{Oracle (\%)} & \textbf{Bld.\ Err.\ (\%)} & \textbf{Crash/Hang (\%)} \\
\midrule
CPU-only & Pure-C++ & 53 & 62.0 & 47.2 & 34.0 & 48.1\oragain{+14.2} & 19.8 & 0.2 \\
CPU-only & Pure-Python & 15 & 42.5 & 38.0 & 21.7 & 28.3\oragain{+6.7} & 2.5 & 0.0 \\
CPU-only & Mixed C++\&Python & 3 & 16.7 & 25.9 & 0.0 & 4.2\oragain{+4.2} & 41.7 & 0.0 \\
On-device NPU & Pure-C++ & 16 & 53.1 & 67.2 & 27.3 & 39.1\oragain{+11.7} & 36.7 & 3.9 \\
On-device NPU & Pure-Python & 52 & 55.3 & 46.6 & 30.5 & 37.5\oragain{+7.0} & 13.2 & 2.9 \\
On-device NPU & Mixed C++\&Python & 18 & 31.2 & 37.0 & 22.2 & 20.8\oradrop{-1.4} & 19.4 & 10.4 \\
\midrule
\rowcolor{grpBg}\multicolumn{9}{@{}l}{\textbf{NPU Device Count Tier (All Languages)}} \\
\multicolumn{2}{@{}l}{\hspace{0.45em}0 NPU} & 71 & 56.0 & 44.3 & 29.9 & 42.1\oragain{+12.1} & 17.1 & 0.2 \\
\multicolumn{2}{@{}l}{\hspace{0.45em}1 NPU} & 80 & 50.0 & 49.0 & 28.9 & 35.6\oragain{+6.7} & 19.2 & 3.9 \\
\multicolumn{2}{@{}l}{\hspace{0.45em}2 NPU} & 3 & 45.8 & 57.5 & 33.3 & 33.3\oragain{+0.0} & 8.3 & 4.2 \\
\multicolumn{2}{@{}l}{\hspace{0.45em}4 NPU} & 3 & 50.0 & 22.6 & 4.2 & 0.0\oradrop{-4.2} & 20.8 & 25.0 \\
\bottomrule
\end{tabular}
\caption{\textbf{Cross-tabulation of hardware execution by language coupling and NPU tier} pooled across eight configurations. Build error and crash/hang percentages reflect raw evaluation runs.}
\label{tab_app_dev_lang}
\end{table*}

\subsection{Execution Outcomes and Platform Failure Taxonomy}
\label{app_outcomes}

Table~\ref{tab_app_outcomes_per_cfg} reports all six evaluation outcomes for every configuration under both Raw and Oracle-location settings, and Figure~\ref{fig_app_interaction_cdf}b contrasts the pooled outcome distributions. Crucially, while oracle localization converts 111 failed trajectories into resolved runs (raising resolution from 29.0\% to 37.8\% and lowering fail-to-pass failures from 46.8\% to 38.9\%), \emph{build/compile errors remain completely unchanged} at 227 raw (18.1\%) versus 230 oracle (18.3\%), and runtime crashes or hangs stay nearly constant at 33 raw (2.6\%) versus 30 oracle (2.4\%). Platform integration barriers are therefore structurally orthogonal to fault localization.

\begin{table*}[t]
\centering
\scriptsize
\setlength{\tabcolsep}{3.0pt}
\renewcommand{\arraystretch}{1.14}
\begin{tabular}{@{}llcccccc>{\columncolor{white}}p{2pt}cccccc@{}}
\toprule
 & & \multicolumn{6}{c}{Raw Setting ($n=157$ each)} & & \multicolumn{6}{c}{Oracle Location ($n=157$ each)} \\
\cmidrule(lr){3-8}\cmidrule(lr){10-15}
Model & Agent & Res. & F2P & Build & Crash & P2P & Apply & & Res. & F2P & Build & Crash & P2P & Apply \\
\midrule
DeepSeek-V4.1-Flash\modelicon{deepseek} & Claude Code & 54 & 63 & 35 & 2 & 1 & 2 & & 61 & 57 & 34 & 2 & 3 & 0 \\
DeepSeek-V4.1-Flash\modelicon{deepseek} & DSH & 49 & 70 & 30 & 6 & 2 & 0 & & 64 & 55 & 33 & 4 & 1 & 0 \\
GPT-6-astra\modelicon{openai} & Codex & 46 & 67 & 29 & 8 & 5 & 2 & & 55 & 61 & 30 & 5 & 4 & 2 \\
DeepSeek-V4.1-Flash\modelicon{deepseek} & Codex & 44 & 78 & 29 & 1 & 4 & 1 & & 48 & 60 & 37 & 7 & 2 & 3 \\
Qwen3.8-Max\modelicon{qwen} & Codex & 44 & 71 & 30 & 5 & 7 & 0 & & 61 & 65 & 24 & 5 & 1 & 1 \\
GPT-6.1-sol\modelicon{openai} & Codex & 44 & 83 & 21 & 5 & 4 & 0 & & 65 & 66 & 19 & 4 & 3 & 0 \\
Qwen3.8-Max\modelicon{qwen} & DSH & 42 & 82 & 24 & 2 & 4 & 3 & & 66 & 62 & 23 & 2 & 3 & 1 \\
Qwen3.8-Max\modelicon{qwen} & Claude Code & 41 & 74 & 29 & 4 & 4 & 5 & & 55 & 63 & 30 & 1 & 1 & 7 \\
\midrule
\multicolumn{2}{@{}l}{\textbf{Total (1,256 each)}} & \textbf{364} & \textbf{588} & \textbf{227} & \textbf{33} & \textbf{31} & \textbf{13} & & \textbf{475} & \textbf{489} & \textbf{230} & \textbf{30} & \textbf{18} & \textbf{14} \\
\multicolumn{2}{@{}l}{Share of runs (\%)} & 29.0 & 46.8 & 18.1 & 2.6 & 2.5 & 1.0 & & 37.8 & 38.9 & 18.3 & 2.4 & 1.4 & 1.1 \\
\bottomrule
\end{tabular}
\caption{\textbf{Per-configuration execution outcomes under Raw and Oracle-location settings} across all 1{,}256 raw and 1{,}256 oracle runs. Abbreviations: \textit{Res.} resolved, \textit{F2P} fail-to-pass failure, \textit{Build} build/compile error, \textit{Crash} runtime crash or timeout, \textit{P2P} pass-to-pass regression, \textit{Apply} patch application failure.}
\label{tab_app_outcomes_per_cfg}
\end{table*}

Inspecting granular failure subclasses across the 260 raw build and runtime failures confirms concrete Ascend-platform obstacles. Among the 227 raw build failures, 215 (94.7\%) fail during incremental repository compilation after applying the agent patch, 6 fail source-mutation checks, 5 fail building the test patch against modified symbols, and 1 fails build staging. Among the 33 raw runtime crashes or hangs, 12 stem from on-device NPU hardware aborts, 10 from execution timeouts or worker hangs, 1 from a segmentation fault (\texttt{rc=139}), and 10 from evaluation environment or pre-check aborts triggered by broken artifacts. Box~\ref{box_error_logs} displays four representative masked diagnostic snippets observed directly in evaluation logs.

\begin{figure*}[t]
\begin{appbox}[label={box_error_logs}]{Representative Masked Build and Runtime Failure Logs}
\ttfamily\small
\textbf{[1] Missing CANN/ACL header \& Ninja abort (\texttt{pytorch \#38360}, Build Error):}\\
torch\_npu/csrc/core/npu/npu\_log.h:6:10: fatal error: third\_party/acl/inc/acl/acl\_base.h: No such file or directory\\
ninja: build stopped: subcommand failed.\\[5pt]
\textbf{[2] Broken CMake cache state (\texttt{memfabric \#1499}, Build Error):}\\
CMake Error: The source "/testbed/CMakeLists.txt" does not match the source "/tmp/\_eval\_helper/memfabric-source/CMakeLists.txt" used to generate cache.\\[5pt]
\textbf{[3] Invalid MLIR/HIVM C++ API call (\texttt{AscendNPU-IR \#837}, Build Error):}\\
bishengir/lib/Dialect/HIVM/Transforms/ConvertToHIVMOp.cpp:243:23: error: no matching member function for call to '...'\\[5pt]
\textbf{[4] Distributed worker startup hang/abort (\texttt{vllm-ascend \#9008}, Timeout/Hang):}\\
File ".../vllm/v1/engine/utils.py", line 1178, in wait\_for\_engine\_startup\\
RuntimeError: Engine core initialization failed. Failed core proc(s): \{\}
\end{appbox}
\end{figure*}

\subsection{Module Localization, Trajectory Cost, and Quarterly Breakdown}
\label{app_traj_time}

\begin{figure*}[t]
\centering
\includegraphics[width=\textwidth]{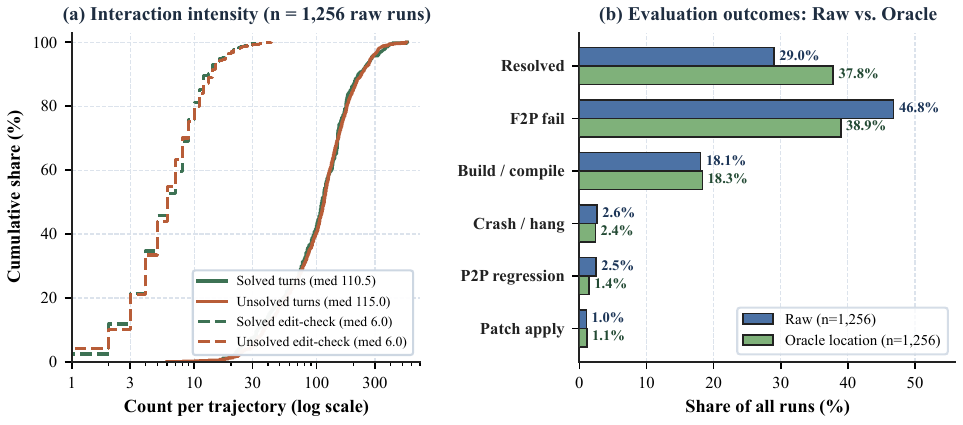}
\caption{\textbf{Trajectory interaction intensity and Raw-versus-Oracle outcome shift.} (a) Cumulative distributions of model-response turns and edit-check cycles across all 1{,}256 raw trajectories for solved and unsolved runs. (b) Share of all six execution outcomes across 1{,}256 raw and 1{,}256 oracle runs, showing that build/compile errors (18.1\% vs.\ 18.3\%) and runtime crashes/hangs (2.6\% vs.\ 2.4\%) persist even with oracle edit locations.}
\label{fig_app_interaction_cdf}
\end{figure*}

Figure~\ref{fig_app_interaction_cdf}a plots the empirical cumulative distributions of API turns and edit-check cycles across all 1{,}256 raw trajectories, confirming nearly overlapping intensity curves for solved (median 110.5 turns, 6.0 edit-check cycles) and unsolved runs (median 115.0 turns, 6.0 cycles)~\citep{majgaonkar2026behaviour}. Table~\ref{tab_app_traj_details} details per-configuration module-level localization, binary localization rates across all three granularities, and solved-versus-unsolved token cost, turn count, edit-check cycles, and search shares. Unsolved trajectories consume more tokens than solved ones in seven of eight configurations and devote a higher share of calls to search/grep in seven of eight configurations.

\begin{table*}[t]
\centering
\scriptsize
\setlength{\tabcolsep}{3.3pt}
\renewcommand{\arraystretch}{1.14}
\begin{tabular}{@{}llccccc>{\columncolor{white}}p{2pt}cccc@{}}
\toprule
 & & \multicolumn{5}{c}{Raw Localization (\%)} & & \multicolumn{4}{c}{Trajectory Behavior (Solved / Unsolved)} \\
\cmidrule(lr){3-7}\cmidrule(lr){9-12}
Model & Agent & File Loc. & Mod.\ P & Mod.\ R & Mod.\ Loc. & Func.\ Loc. & & Tokens & Med.\ Turns & Med.\ Cycles & Search (\%) \\
\midrule
DeepSeek-V4.1-Flash\modelicon{deepseek} & Claude Code & 54.1 & 64.0 & 61.0 & 39.5 & 21.8 & & 337K / 330K & 180 / 181 & 8.5 / 8.0 & 49.6 / 49.4 \\
DeepSeek-V4.1-Flash\modelicon{deepseek} & DSH & 52.2 & 60.0 & 59.3 & 35.7 & 22.4 & & 307K / 319K & 119 / 122 & 5.0 / 6.0 & 53.1 / 53.4 \\
GPT-6-astra\modelicon{openai} & Codex & 52.9 & 62.0 & 56.9 & 35.0 & 19.9 & & 182K / 199K & 43 / 47 & 5.0 / 5.0 & 44.1 / 46.1 \\
DeepSeek-V4.1-Flash\modelicon{deepseek} & Codex & 50.3 & 62.0 & 56.8 & 33.8 & 23.1 & & 287K / 298K & 117 / 109 & 5.0 / 4.0 & 50.2 / 51.9 \\
Qwen3.8-Max\modelicon{qwen} & Codex & 53.5 & 62.4 & 59.8 & 37.6 & 23.7 & & 208K / 219K & 120 / 125 & 7.0 / 6.0 & 44.6 / 47.8 \\
GPT-6.1-sol\modelicon{openai} & Codex & 52.9 & 61.0 & 58.9 & 36.3 & 21.2 & & 185K / 216K & 36 / 41 & 4.0 / 6.0 & 42.2 / 43.8 \\
Qwen3.8-Max\modelicon{qwen} & DSH & 50.3 & 58.3 & 57.7 & 36.3 & 19.2 & & 240K / 278K & 118 / 146 & 6.0 / 7.0 & 41.1 / 44.8 \\
Qwen3.8-Max\modelicon{qwen} & Claude Code & 54.8 & 61.1 & 58.9 & 35.7 & 20.5 & & 211K / 240K & 134 / 138 & 9.0 / 9.0 & 35.8 / 39.4 \\
\midrule
\multicolumn{2}{@{}l}{\textbf{Pooled / Mean}} & \textbf{52.6} & \textbf{61.4} & \textbf{58.7} & \textbf{36.2} & \textbf{21.5} & & \textbf{248K / 261K} & \textbf{110.5 / 115.0} & \textbf{6.0 / 6.0} & \textbf{45.1 / 47.1} \\
\bottomrule
\end{tabular}
\caption{\textbf{Per-configuration module localization and trajectory behavior} across all 1{,}256 raw trajectories. Binary \textit{Loc.} marks trajectories covering all gold targets at the stated granularity; trajectory columns report solved versus unsolved averages (tokens, search share) or medians (API turns, edit-check cycles).}
\label{tab_app_traj_details}
\end{table*}

Finally, Table~\ref{tab_app_quarterly} reports exact quarterly resolved rates across all eight configurations from 2025 Q3 through 2026 Q4 (plus the single 2023 Q4 instance omitted from Figure~\ref{fig_rq4_execution_cost_time}c), verifying stable cross-model difficulty without monotonic temporal decay~\citep{zhang2025swebenchlive,badertdinov2025swerebench}.

\begin{table*}[t]
\centering
\scriptsize
\setlength{\tabcolsep}{3.6pt}
\renewcommand{\arraystretch}{1.14}
\begin{tabular}{@{}lrccccccccc@{}}
\toprule
\textbf{Quarter} & \textbf{$n$} & \textbf{CC DS-4.1} & \textbf{DSH DS-4.1} & \textbf{Codex GPT-6a} & \textbf{Codex DS-4.1} & \textbf{Codex Qwen} & \textbf{Codex GPT-6.1} & \textbf{DSH Qwen} & \textbf{CC Qwen} & \textbf{Pooled} \\
\midrule
2023 Q4$^{\dagger}$ & 1 & 0.0 & 0.0 & 0.0 & 0.0 & 100.0 & 100.0 & 100.0 & 100.0 & \textbf{50.0} \\
2025 Q3 & 12 & 25.0 & 33.3 & 16.7 & 25.0 & 25.0 & 16.7 & 16.7 & 25.0 & \textbf{22.9} \\
2025 Q4 & 34 & 55.9 & 44.1 & 29.4 & 32.4 & 35.3 & 29.4 & 41.2 & 41.2 & \textbf{38.6} \\
2026 Q1 & 32 & 37.5 & 25.0 & 25.0 & 25.0 & 34.4 & 21.9 & 21.9 & 15.6 & \textbf{25.8} \\
2026 Q2 & 44 & 27.3 & 27.3 & 25.0 & 25.0 & 15.9 & 25.0 & 22.7 & 15.9 & \textbf{23.0} \\
2026 Q3 & 22 & 31.8 & 36.4 & 54.5 & 40.9 & 36.4 & 45.5 & 27.3 & 40.9 & \textbf{39.2} \\
2026 Q4 & 12 & 8.3 & 16.7 & 25.0 & 16.7 & 16.7 & 25.0 & 16.7 & 16.7 & \textbf{17.7} \\
\midrule
\textbf{All quarters} & \textbf{157} & 34.4 & 31.2 & 29.3 & 28.0 & 28.0 & 28.0 & 26.8 & 26.1 & \textbf{29.0} \\
\bottomrule
\end{tabular}
\caption{\textbf{Quarterly raw resolved rates (\%) across all eight configurations.} $^{\dagger}$The single 2023 Q4 instance is included here for completeness and omitted from the multi-quarter trend in Figure~\ref{fig_rq4_execution_cost_time}c.}
\label{tab_app_quarterly}
\end{table*}

\section{Qualitative Case Studies}
\label{app_case_study}

\begin{figure*}[t]
\centering
\includegraphics[width=\textwidth]{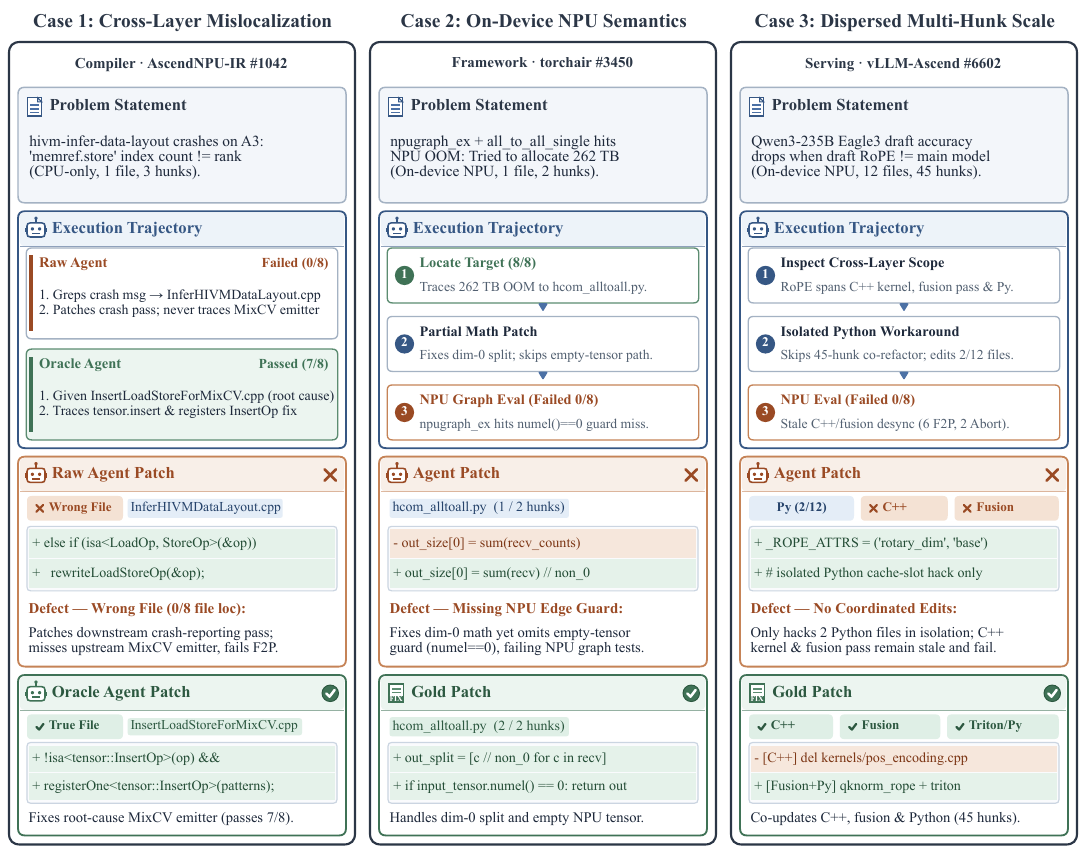}
\caption{\textbf{Three progressive failure modes across the AI infrastructure stack.} Case 1 (\texttt{AscendNPU-IR \#1042}) illustrates cross-layer mislocalization where raw agents patch a downstream crash pass and fail all eight runs, whereas oracle localization redirects agents to the upstream MixCV emitter and resolves seven of eight runs. Case 2 (\texttt{torchair \#3450}) illustrates on-device NPU semantics where every configuration locates the exact file yet omits an empty-tensor graph guard, failing all raw and oracle runs. Case 3 (\texttt{vLLM-Ascend \#6602}) illustrates dispersed multi-hunk scale where agents apply isolated Python workarounds instead of coordinating 45 hunks across C++ kernels, fusion passes, and Python/Triton code, failing all raw and oracle runs.}
\label{fig_app_case_study}
\end{figure*}

Figure~\ref{fig_app_case_study} synthesizes our quantitative findings from Sections~\ref{sec_rq2} through~\ref{sec_rq4} into three progressive failure modes spanning the compiler, framework/graph, and serving layers.

\subsection{Case 1: Cross-Layer Mislocalization (\texttt{AscendNPU-IR \#1042})}
\label{app_case1}

In \texttt{AscendNPU-IR \#1042} (CPU-only, 1 implementation file, 3 hunks), the \texttt{hivm-infer-data-layout} compiler pass crashes on Ascend A3 with the diagnostic \texttt{'memref.store' op store index operand count not equal to memref rank}. Under raw evaluation, every one of the eight agent configurations greps the crash message, navigates directly to the downstream reporting pass \texttt{InferHIVMDataLayout.cpp}, and patches load/store handling locally (0/8 file localization, 0/8 resolved). None traces the malformed IR upstream to the MixCV lowering pass that emitted the mismatched store. When oracle localization supplies the true root-cause file \texttt{InsertLoadStoreForMixCV.cpp}, agents immediately trace the upstream \texttt{tensor.insert} lowering pattern, register the missing \texttt{tensor::InsertOp} rewrite rule, and resolve seven of eight runs. This case exemplifies the compiler-layer unlock observed in Figure~\ref{fig_app_layer_oracle}, where structured MLIR/LIT reproducers enable rapid repair once cross-layer localization is resolved.

\subsection{Case 2: On-Device NPU Semantics (\texttt{torchair \#3450})}
\label{app_case2}

In \texttt{torchair \#3450} (on-device NPU, 1 implementation file, 2 hunks), combining \texttt{npugraph\_ex} graph mode with \texttt{all\_to\_all\_single} triggers an extreme NPU out-of-memory failure attempting to allocate 262\,TB. Localization is not the bottleneck here, as all eight configurations pinpoint \texttt{hcom\_alltoall.py} on their own under raw evaluation (8/8 file localization) and correctly repair the dim-0 split arithmetic (\texttt{out\_size[0] = sum(recv) // non\_0}). Nevertheless, every raw and oracle run fails on-device graph evaluation (0/8 raw, 0/8 oracle). Inspection of the gold patch reveals a second required hunk that guards empty NPU tensors (\texttt{if input\_tensor.numel() == 0: return out}) before graph collective lowering. Without hardware-specific knowledge of Ascend graph-capture edge cases or iterative on-device graph probing, agents stop after fixing the visible math bug and miss the NPU-specific boundary invariant.

\subsection{Case 3: Dispersed Multi-Hunk Coordination (\texttt{vLLM-Ascend \#6602})}
\label{app_case3}

In \texttt{vLLM-Ascend \#6602} (on-device NPU, 12 implementation files, 45 hunks), Qwen3-235B Eagle3 speculative decoding suffers accuracy degradation whenever the draft model's rotary position embedding (RoPE) configuration differs from the main model. Resolving the defect requires coordinated updates across 45 hunks spanning native C++ rotary-embedding kernels, graph fusion passes, and Python/Triton dispatch paths. Across all raw and oracle trajectories, agents inspect the multi-layer scope yet shrink from full cross-language refactoring, settling for isolated two-file Python cache-slot workarounds while leaving the underlying C++ kernels and fusion passes stale. All eight configurations fail under both settings (6 fail-to-pass failures and 2 runtime aborts raw; 0/8 oracle), illustrating how dispersed multi-hunk coupling across C++ and Python defeats current agents even when every gold file and symbol is revealed upfront.

\end{document}